\documentclass[10pt,twocolumn,letterpaper]{article}

\usepackage[pagenumbers]{cvpr}
\usepackage{multirow}
\usepackage{tabularx}
\usepackage{placeins}
\usepackage{float}
\usepackage{afterpage}
\usepackage{placeins}
\usepackage{dblfloatfix}

\usepackage{float}
\usepackage{placeins}
\AddToHook{shipout/after}{
  \ifnum\value{page}=4
    \setcounter{dbltopnumber}{0}
  \else
    \setcounter{dbltopnumber}{1}
  \fi
}

\ExplSyntaxOn
\NewDocumentCommand{\param}{v}
  {
    \texttt
      {
        \seq_set_split:Nnn \l_tmpa_seq { \c_underscore_str } { #1 }
        \seq_use:Nn \l_tmpa_seq { \_\allowbreak }
      }
  }
\ExplSyntaxOff

\definecolor{cvprblue}{rgb}{0.21,0.49,0.74}
\usepackage[pagebackref,breaklinks,colorlinks,allcolors=cvprblue]{hyperref}

\def\confName{}

\title{DRAFTER: Text-Guided Diffusion for Architectural Form Generation with Performance-Driven Refinement via LLM Reparameterization and Evolved Surrogate Models}

\author{
    Evgenii Maslov$^{1}$ \quad Alexandra Vabnits$^{2}$ \quad Denis Karpov$^{1}$ \quad Alexey Morozov$^{1}$ \quad Inga Nellina$^{3}$\\
    Artur Ishmaev$^{3}$ \quad Art Prosvetov$^{1}$ \quad Anastasia Antsiferova$^{1}$ \quad Valentin Khrulkov$^{1}$ \\
	$^1${FusionBrain Lab} \quad $^2${Innopolis University} \quad $^3${PIK DIGITAL}\\
}

\begin{document}

\makeatletter
\g@addto@macro\@maketitle{
\begin{minipage}{\textwidth}
	\centering
	\includegraphics[width=\textwidth]{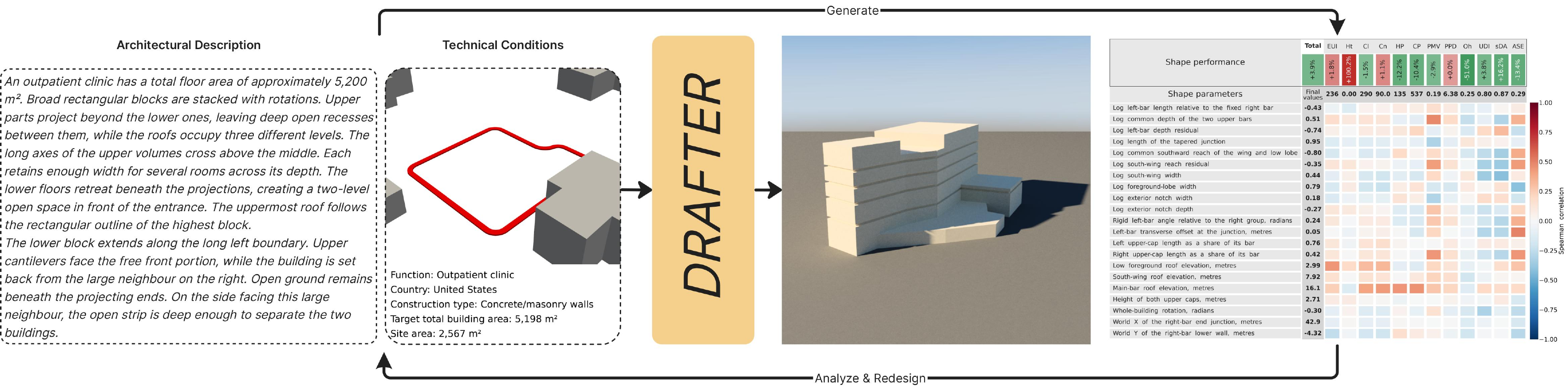}
	\captionof{figure}{\textbf{Performance-driven architectural design with DRAFTER.} The architect provides an architectural description, site information and the building's technical conditions.
DRAFTER generates a form, optimizing energy use, daylight and thermal comfort.
The architect reviews these results and revises the design until architectural expression and technical quality are in balance.}
	\label{fig:drafter}
\end{minipage}
\par\vspace{\textfloatsep}
}
\makeatother

\maketitle

\begin{abstract}
Architectural massing must reconcile a spatial concept with site constraints and performance.
Text-to-3D models generate expressive shapes, while performance search needs editable geometry and fast evaluation.
We introduce DRAFTER, connecting these regimes through text-guided diffusion, LLM reparameterization and evolved surrogates.
A diffusion model adapted with geometry-grounded captions proposes a massing, and an LLM repairs contour noise, gaps and disconnected parts.
A second LLM turns the repaired sketch into executable parameterizations; short optimization probes then guide one building-specific search space.
Differential evolution searches this space with surrogates for twelve energy, peak-load, comfort and daylight metrics, conditioned on weather, surrounding geometry, program and construction.
Surrogate features are evolved offline and paired with tuned regressors.
On 100 architect-authored tasks across 28 countries and territories, 16 programs and eight climate zones, DRAFTER reports the lowest Inception and DINOv2 distances, competitive text alignment, and strong simulation-verified peak-load and daylight performance.
\end{abstract}

\section{Introduction}
\label{sec:introduction}

Building massing establishes the arrangement, proportions and heights of an architectural project.
Designers must express a spatial concept while accommodating the site, neighbouring buildings and technical requirements.
These geometric decisions influence daylight, thermal comfort and energy demand, with competing effects across climates and uses.
A useful generative method should support both architectural expression and performance refinement.

Text-to-3D models such as TRELLIS~\cite{xiang2025trellis} generate shapes from language, but their meshes do not directly expose architectural controls for design exploration.
Procedural systems such as EvoMass~\cite{wang2024evomass} optimize explicit variables within predefined typologies.
LLM-based systems such as Text2BIM~\cite{du2024text2bim} generate executable modeling programs and refine them through feedback.
Connecting generation to numerical search raises a central question: how can an architectural sketch become a search space that permits substantial performance improvements while retaining its defining organization?

Arbitrary vertex edits can distort coherent wings, joints and repeated elements, while global scale and placement alone offer limited architectural adaptation.
A useful parameterization must identify meaningful building parts and vary their dimensions and relationships coherently.
It must also expose solutions that an optimizer can discover efficiently, without repeatedly invoking expensive physical simulation.

We introduce DRAFTER, a method linking text-guided diffusion to performance refinement through executable program generation (Fig.~\ref{fig:drafter}).
We adapt diffusion to CDBM building massings~\cite{maslov2026cdbm} using geometry-grounded captions, then use multimodal LLM repair to regularize the generated sketch.
A parameterizing LLM proposes complementary architectural programs; parallel optimization probes provide feedback for synthesizing a final search space.
The repaired geometry supplies the architectural reference, while dimensional controls permit changes in proportions, height and placement.
Offline, GigaEvo~\cite{khrulkov2025gigaevo} evolves feature-extraction programs for regressors predicting twelve performance metrics under geometry, weather, context, program and construction conditions.
These fixed surrogates support differential-evolution search; EnergyPlus and Radiance independently evaluate final designs.

Our contributions are:
\begin{itemize}
    \item DRAFTER, a method for text-to-massing generation that combines diffusion adaptation, multimodal LLM repair, feedback-driven reparameterization and numerical refinement with evolved performance surrogates.
    \item Performance surrogates for twelve energy, peak-load, comfort and daylight metrics. They approximate the EnergyPlus and Radiance solvers under local weather, surrounding geometry, program and construction, with a mean $R^2$ of 0.9788.
    \item DRAFT-Bench, a benchmark of 100 architect-authored design tasks spanning 28 countries and territories, 16 building programs and eight climate zones, for evaluating text alignment, shape quality and physical performance.
\end{itemize}
DRAFTER reduces Inception and DINOv2 FD by 40.9\% and 43.7\% relative to adapted Text2BIM, while obtaining a lower heating peak and higher daylight availability than the non-text EvoMass baseline.

\begin{figure*}[t]
  \centering
  \includegraphics[width=\textwidth]{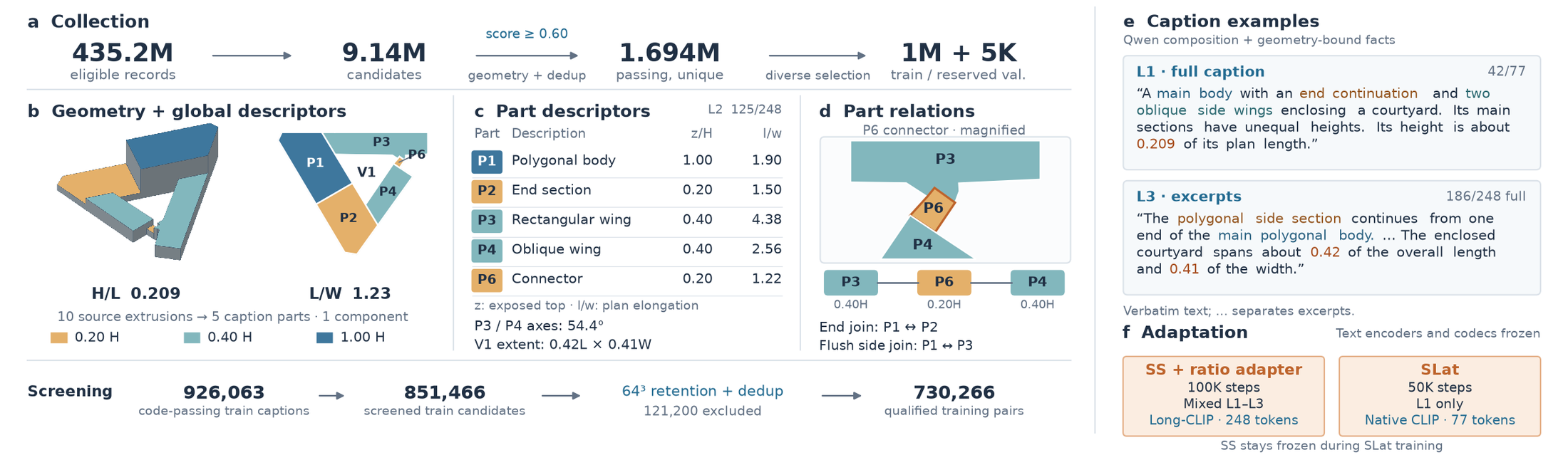}
  \caption{\textbf{CDBM data curation and geometry-grounded captions.}
  A learned Good/Bad form filter and diversity sampling select massings from the CDBM corpus.
  Part identifiers link the courtyard example to measured descriptors, attachment details, and caption excerpts.
  Caption checks and native-resolution qualification retain training pairs for mixed-caption SS adaptation followed by L1-conditioned SLat adaptation. See the \hyperref[sec:diffusion_supplement]{Supplementary Material} for screening and adaptation details.}
  \label{fig:diffusion_training}
\end{figure*}

\begin{figure*}[t]
	\centering
	\includegraphics[width=\textwidth]{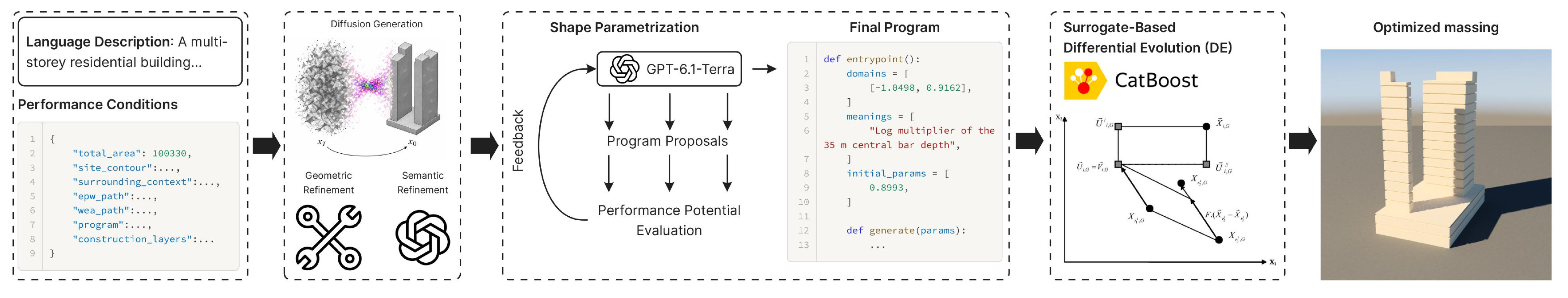}
	\caption{\textbf{Drafter pipeline.}
Text-guided diffusion generates a preliminary form from the architectural description, with its geometry corrected algorithmically and then by an LLM.
The LLM turns the form into a program in a feedback loop: several views and geometric specifications yield candidate programs, and a short optimizer run scores their improvement potential.
The report is fed back, and the model produces the final program.
Differential evolution then optimizes its parameters, guided by surrogates of expensive numerical evaluations trained by LLM-guided feature evolution.}
	\label{fig:drafter-pipeline}
\end{figure*}

\section{Related Works}
\label{sec:related_works}

\paragraph{3D generative models.}
Diffusion baselines model implicit-function parameters in Shap-E~\cite{jun2023shape}, structured Gaussians in GaussianCube~\cite{zhang2024gaussiancube}, and structured 3D latents in TRELLIS~\cite{xiang2025trellis}.
LGM~\cite{tang2024lgm} and InstantMesh~\cite{xu2024instantmesh} reconstruct geometry from diffusion-generated views; LN3Diff~\cite{lan2024ln3diff} and 3DTopia-XL~\cite{chen2025topiaxl} learn latent diffusion over neural fields and primitives, respectively.
Autoregressive alternatives include OctGPT~\cite{wei2025octgpt} with multiscale octree tokens and SAR3D~\cite{chen2025sar3d} with multiscale quantized latents; AR3D-R1~\cite{tang2026ar3dr1} adds reinforcement learning to autoregressive text-to-3D generation.
Architectural use additionally requires control over proportions and part relationships.
Cap3D~\cite{luo2023cap3d} constructs supervision from rendered views, while Text2CAD~\cite{khan2024text2cad} uses descriptions at multiple levels of geometric detail.
We build on these ideas with measured geometric facts and hierarchical captions to adapt TRELLIS to building massings.

\paragraph{Massing generation methods.}
Procedural methods such as EvoMass~\cite{wang2024evomass} expose additive and subtractive operations for exploring building typologies; these generators support daylighting and solar optimization~\cite{lou2025daylighting}.
Learning-based methods such as CoMa~\cite{maslov2026coma} generate structured massings from urban context. Text2BIM~\cite{du2024text2bim} uses language-model agents to generate BIM models through code
and refine them using model-checking feedback.
The available geometric operations and parameters determine which forms subsequent search can explore.
Our pipeline starts from a text-generated form and converts it into polygonal extrusions, providing an editable representation for parametrization and optimization.

\paragraph{Surrogate optimization.}
Surrogate models reduce the simulation cost of performance-driven building optimization~\cite{huang2025performance}.
Opossum~\cite{wortmann2017opossum} uses radial-basis-function models for architectural search, while Brownlee and Vanmosuinck~\cite{brownlee2025glazing} combine an MLP surrogate with NSGA-II for glazing design.
These methods accelerate search over explicit design variables.
Our setting connects this performance search to parameters derived from a generated massing, linking the initial design brief to subsequent physical evaluation.
Surrogate accuracy and simulation-verified design improvements remain distinct evaluation targets.

\section{Methodology}
\label{sec:methodology}

\subsection{Text-to-3D Generation}
\label{sec:diffusion}

\paragraph{CDBM building corpus.}
We curate building massings from CDBM~\cite{maslov2026cdbm} using a CatBoost~\cite{prokhorenkova2018catboost} classifier trained on 2,331 manually labeled examples with 45 geometric features. The label \emph{Good} denotes forms the annotators wanted the generator to produce. Screening 9.14M candidates at a score of at least $0.60$ yields 1.694M unique passing forms. Diversity sampling retains one million training-source forms and 5,000 reserved source forms, with priority given to height variation and courtyards.

\paragraph{Parts and descriptors.}
We align the footprint with its minimum-area bounding rectangle ($L\geq W$) and partition exposed roof regions into rectangles and polygonal parts. From the original extrusions we measure overall height $H$, the ratios $H/L$ and $L/W$, part areas and roof elevations, contacts between parts, and the extent and depth of openings (Fig.~\ref{fig:diffusion_training}).

\paragraph{Geometry-grounded captions.}
Following multiview captioning~\cite{luo2023cap3d}, Qwen3.6-35B-A3B receives two oblique views, a roof view, the labeled diagram and measured attributes.
The model describes the arrangement of named parts. Code inserts measurements and checks the text for contradictions with the geometry. L1 summarizes composition and includes $H/L$. L2 adds relative roof heights and $L/W$. L3 provides the most detail on attachments, part proportions and openings. The Long-CLIP~\cite{zhang2024longclip} budgets are 77/248/248 tokens. Caption screening, geographic exclusions, $64^3$ target checks and rotation-aware deduplication retain 730,266 buildings with three captions each.

\vspace{-1.1em}

\paragraph{Diffusion adaptation and inference.}
TRELLIS~\cite{xiang2025trellis} first predicts which grid cells the building surface occupies (sparse structure, SS). It then generates features on those cells (structured latents, SLat), which a frozen decoder turns into a mesh. We adapt SS with uniformly sampled L1/L2/L3 captions encoded by Long-CLIP. An optional adapter extracts $H/L$ and $L/W$ from fixed caption templates and adds a global proportion signal to the SS denoiser. The signal is zero when neither ratio is supplied.
We adapt the SLat flow with L1 captions encoded by native CLIP and surface cells from the source geometry. At inference, SLat receives the cells predicted by SS. Both stages retain flow matching and use frozen text encoders and geometry codecs. In direct inference, both receive the original brief within their respective 248- and 77-token limits, using 25 steps per stage and one sample per brief. The brief supplies all conditioning information for diffusion.
Structural conversion and fixed cleanup produce polygonal extrusions $(P_i,z_i^{\min},z_i^{\max})$, including inner rings, normalized to $[-0.5,0.5]^3$.
Appendix~\ref{sec:diffusion_supplement} details the training data, settings, and diagnostics.

\paragraph{LLM-based geometric repair.}
A multimodal LLM receives the extrusion JSON, two oblique views, a roof plan and the brief.
It regularizes noisy contours using straight segments, rectangles, arcs and symmetry rules, removes slivers, and repairs unintended gaps or floating parts.
Instructions preserve principal masses, courtyards, supported cantilevers and height order, balancing the sketch with the brief.
Malformed JSON is returned for repair.
Uniform scaling using a volume-based area estimate and centering on the site define the repaired massing $B_0$; optimization handles exact area and site compliance.

\subsection{Mesh-to-Program Reparameterization}
\label{sec:parametrization}
The generated massing is a fixed solid. This stage turns it into one executable program whose parameters are searched by the performance optimization of Section~\ref{sec:surrogates}. The massing is first encoded so that its geometric relations are explicit. A portfolio of programs is then proposed, and each program is probed by a short surrogate search. Those probe outcomes guide the synthesis of the single program passed to the final optimization.

\vspace{-1em}

\paragraph{Geometric relation encoding.}
The parametrization prompt receives the source massing as a JSON list of extrusions in site coordinates, in metres. Each extrusion stores an outer ring, optional holes, and bottom and top elevations. The same prompt includes the site contour and the target floor area. Four representations of this massing are attached. A rendered solid shows the original volume. A second JSON copy moves the footprint to its centroid and rotates it so that the long side of its minimum-area bounding rectangle lies on the horizontal axis; elevations are unchanged. In this centered copy, a plan drawing marks inward and outward corners, and a boundary table lists every outer vertex in the same coordinates, with its position, signed turning angle, and the direction and length of the outgoing edge.

\paragraph{Program proposal generation.}
One prompt returns a portfolio of $K$ executable programs in a single module,
\begin{equation}
\mathcal{P}_k=(f_k,\Theta_k,\mu_k,\theta_k^0),\ 
f_k:\Theta_k{=}\prod_{i=1}^{d_k}[\ell_{ki},u_{ki}]\rightarrow\mathcal{B},
\end{equation}
where $\mathcal{B}$ is the space of extrusion massings, $\theta_k^0\in\Theta_k$ is the initial vector, and $\mu_k$ gives the architectural meaning of each coordinate. The alternatives parameterize different dimensions of the same source composition and may differ in the level of detail; a changed initial vector alone does not make a new proposal. Each program is then probed with the optimization setup of Section~\ref{sec:surrogates}. The $K$ searches run in parallel. Within a budget of 120 feasible surrogate evaluations, the search returns the best parameter vector found in $\Theta_k$, and the proposal is assessed by the predicted performance of the massing at that vector.

\paragraph{Probe-guided program synthesis.}
The feedback retains every tested proposal. For each one it records the program, its parameter domains and meanings, the aggregate and per-metric predicted gains of the best vector found, that vector in both raw and normalized coordinates, and the search diagnostics; a failed probe records the error instead of a gain. This record is appended to the original geometric prompt. The best program is attached separately with its initial vector replaced by the parameters discovered in its probe, and renderings of up to two strongest successful probes are added to the original images. A second call reads this feedback and returns one executable program for the final search.

\subsection{Surrogate-Based Performance Optimization}
\label{sec:surrogates}
The program from Section~\ref{sec:parametrization} reconstructs the diffusion massing of Section~\ref{sec:diffusion} at its initial parameters. This stage searches those parameters for building performance. Twelve annual metrics, evaluated under technical conditions that stay fixed as the geometry changes, define the objective. Surrogate models are trained to approximate the physical solvers, and differential evolution uses them to select the returned massing.

\paragraph{Performance objectives and technical conditions.}
Predicted performance depends on technical conditions that stay fixed while the massing changes. The conditions are the site contour, the geometry of the surrounding buildings, which shade the massing, and the local weather: dry-bulb temperature, humidity, atmospheric pressure, wind speed and direction, and direct and diffuse solar radiation, including the daylight sky. The operating program specifies occupancy density and activity, lighting and equipment power, infiltration and ventilation, heating and cooling setpoints, optional humidity setpoints, and gas, service-hot-water and exhaust loads, with schedules for the quantities that vary through the day. Construction specifies the layers of exterior and interior walls, floors, roofs, windows and skylights.

The optimization objective comprises twelve annual quantities of the building under these conditions. Heating (Ht) and cooling (Cl) are the annual heating and cooling demand per floor area, and their peaks (HP, CP) are the highest heating and cooling powers. Energy use intensity (EUI) is the annual site energy per floor area, covering electricity, fuel, heating and cooling. Operational carbon (Cn) is the carbon dioxide emitted by that energy use, per floor area. The predicted mean vote (PMV) is the absolute ISO~7730 thermal-comfort vote~\cite{iso77302005}, and the predicted percentage dissatisfied (PPD) is the share of occupants dissatisfied with the thermal environment. Overheating hours (Oh) count the hours that are too warm. Useful daylight illuminance (UDI) is the share of work-plane observations between 100 and 3000~lux, spatial daylight autonomy (sDA) is the share of the work plane above 300~lux for at least half the hours, and annual sunlight exposure (ASE) is the share exposed to direct illuminance above 1000~lux for more than 250 hours. UDI and sDA are maximized; every other metric is minimized.

\paragraph{Surrogate models training.}
To accelerate evaluation of the twelve performance quantities on candidate massings during optimization, we train surrogate models that approximate their exact EnergyPlus~\cite{crawley2001energyplus} and Radiance~\cite{ward1994radiance} values. The training set is drawn from CDBM~\cite{maslov2026cdbm}, excluding regions that appear in the benchmark of Section~\ref{sec:evaluation_details}. We keep $25{,}143$ buildings for feature evolution and $66{,}588$ for regressor training. We take surroundings and weather from the site, the program from a DOE prototype for function and size~\cite{doecommercialprototypes}, and the construction from an ASHRAE~90.1-2019 climate set~\cite{ashrae9012019}; solvers compute the targets.

We use GigaEvo~\cite{khrulkov2025gigaevo} to evolve one program per metric group, mapping geometry and conditions to predictive features: energy (EUI, Ht, Cl, Cn), peaks (HP, CP), comfort (PMV, PPD, Oh) and daylight (UDI, sDA, ASE). GPT-6.1 Terra, at medium reasoning effort, writes each mutation from the parent program, its fitness, the per-metric scores and the mean absolute SHAP values. Fitness is the mean five-fold validation $R^2$ of the regressors trained on the program's features, averaged over the group and clipped to $[-1,1]$. Programs are stored on six MAP-Elites islands by fitness, per-metric quality, climate and geometry use, program and construction use, and extraction time; parents are drawn from these islands, and the highest-fitness program is kept for the group.

The four programs featurize the $66{,}588$ training buildings, and Optuna~\cite{akiba2019optuna} selects per metric an XGBoost, LightGBM, Extra Trees or CatBoost regressor in 60 five-fold $R^2$ trials on $1{,}000$ buildings, refitting the winner on all finite targets.

\vspace{-0.6em}

\paragraph{Building performance optimization.}
Differential evolution~\cite{storn1997differential} searches the program of Section~\ref{sec:parametrization} with population $40$, scale factor $0.8$, crossover rate $0.9$ and $1{,}500$ feasible surrogate evaluations. The generator realizes $\theta$ and scales the plan about the vertex centroid by $\sqrt{A_{\star}/A(f(\theta))}$, elevations unchanged; floor-area error above $5\%$, an outside-site footprint above $10^{-4}$, and invalid geometry never enter the budget. For $g\in(0,1]$, intent guidance rejects a massing whose symmetric mean nearest-vertex distance to the source exceeds $0.2(1-g)$ after planar alignment and normalization by the source footprint diagonal and height. Surrogates score a feasible massing $B$ by
\begin{equation}
J(B)=\frac{1}{12}\sum_{j=1}^{12} s_j\frac{\widehat{m}_j(B,c)-\widehat{m}_j(B_0,c)}{\max(|\widehat{m}_j(B_0,c)|,\epsilon_j)},
\end{equation}
where $B_0$ is the diffusion massing of Section~\ref{sec:diffusion} at the initial parameters, $s_j=-1$ for UDI and sDA and $+1$ otherwise, and $\boldsymbol\epsilon=(10,5,5,5,1,1,0.1,5,100,0.1,0.1,0.1)$ is in the metric order above. The search returns the lowest feasible $J$, or $B_0$ if none improves it.

\section{Experiments}

\subsection{DRAFT-Bench}
\label{sec:evaluation_details}

\begin{figure}[htbp]
	\centering
	\includegraphics[width=\columnwidth]{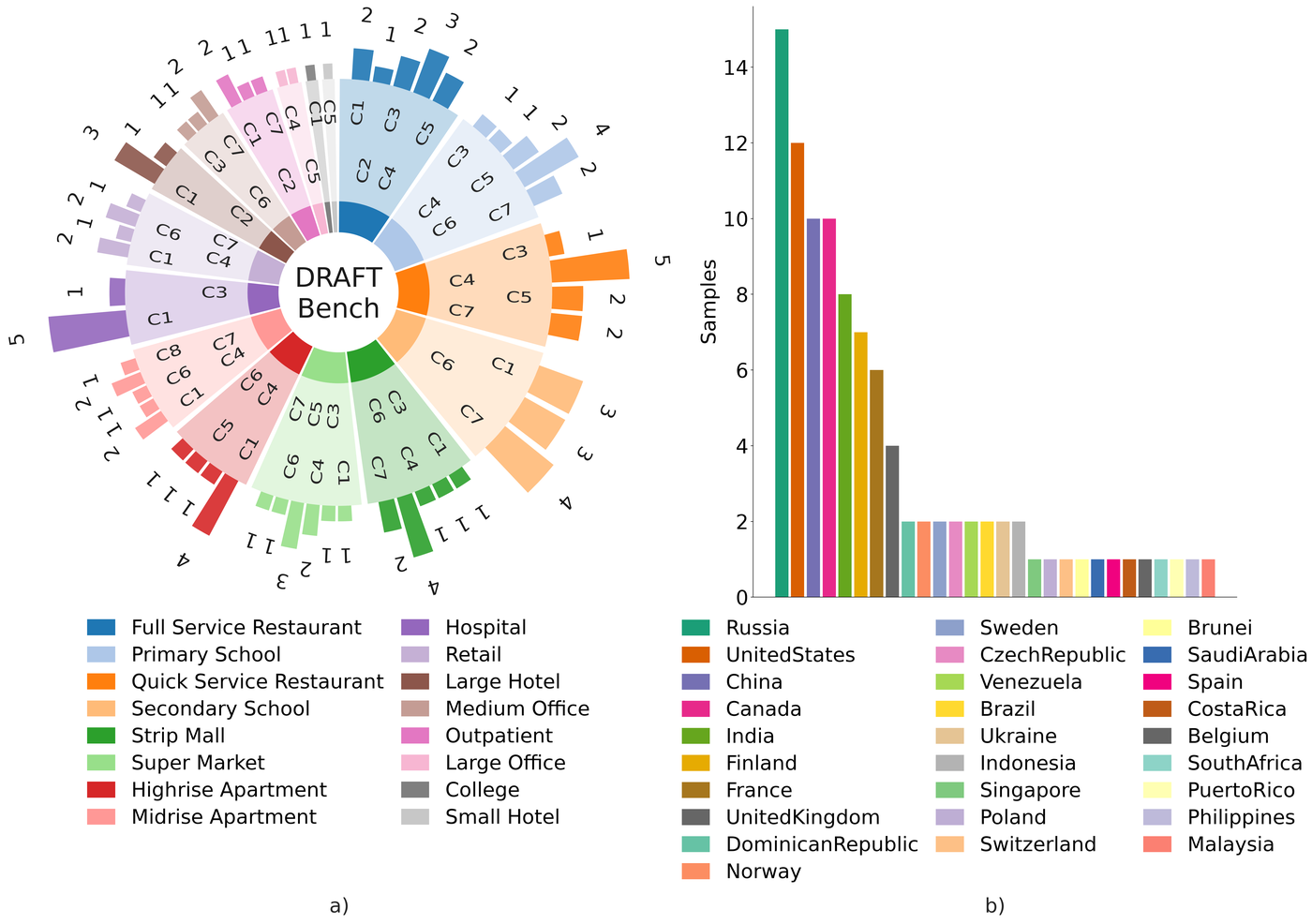}
	\caption{\textbf{Benchmark composition.}
(a)~Building programs and the number of tasks in each DOE climate zone.
(b)~Number of tasks by country.}
	\label{fig:benchmark}
\end{figure}

To evaluate massing generation, we introduce DRAFT-Bench: 100 tasks from 84 regions in 28 countries, 16 programs and all eight climate zones. Each task supplies human-written briefs, the site (contour, surrounding buildings and weather) and the building parameters (target floor area, operating program and construction). Figure~\ref{fig:benchmark} shows programs by climate zone and task counts by country.

\begin{figure*}[t]
    \centering
    \includegraphics[width=\textwidth]{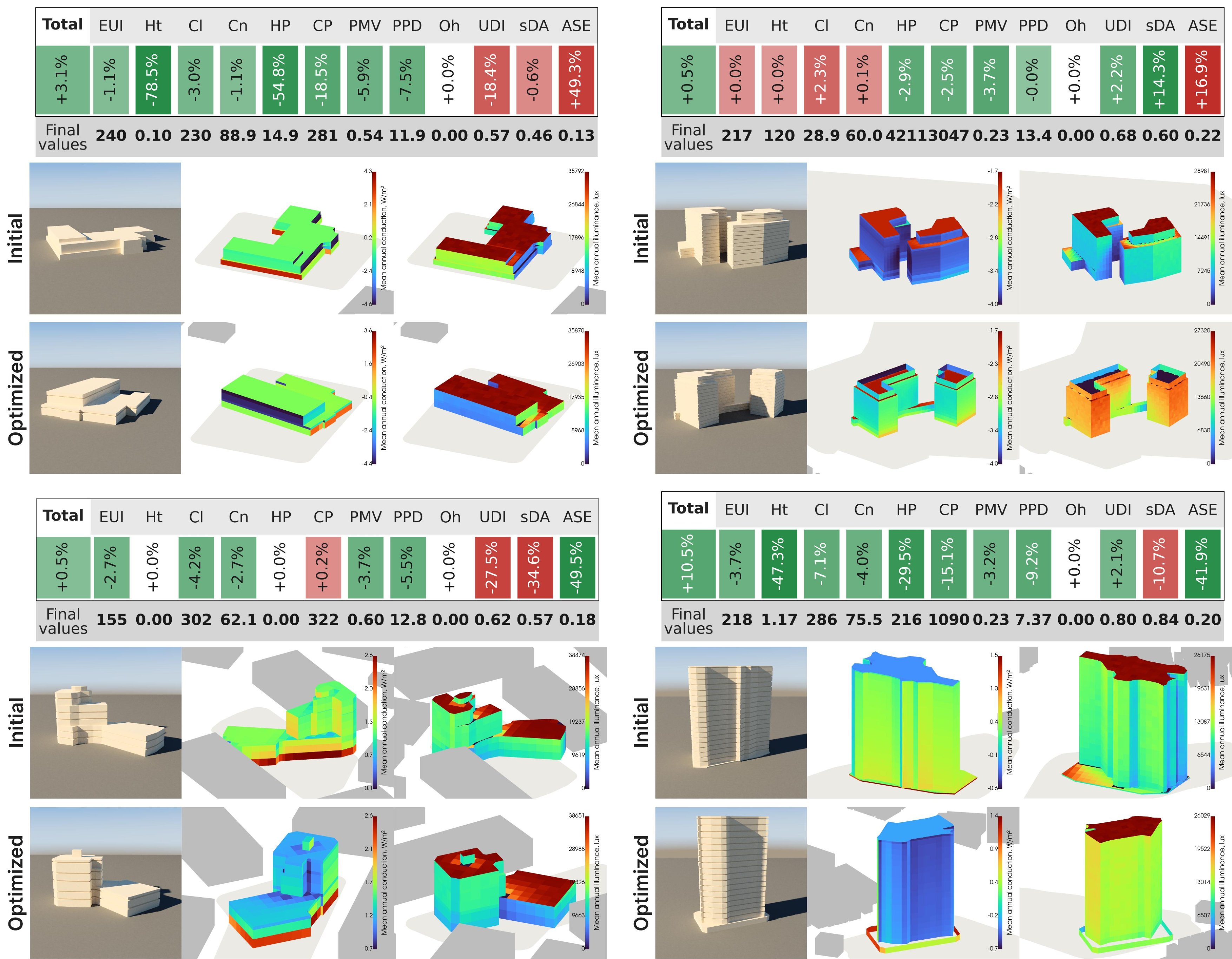}
    \caption{\textbf{DRAFTER generation examples and their performance analysis.}
Each panel shows the initial form from the diffusion model and its optimized version.
Colored cells give the change of every metric relative to the initial form; green is an improvement.
Mean annual conduction and daylight illuminance are mapped over the massing, showing how the shape change made during optimization affects the resulting performance.}
    \label{fig:generation_performance}
\end{figure*}

\vspace{-1em}

\paragraph{Benchmark collection.}
We first train surrogate models that score how difficult each dataset sample is on the performance metrics, separately from the surrogates inside the method.
Feature programs are evolved with the setup of Section~\ref{sec:surrogates} on $27{,}611$ buildings from every CDBM region~\cite{maslov2026cdbm}, and one CatBoost regressor per metric is then fit on the same buildings.
These regressors select $1{,}000$ of the hardest sites, covering every program and climate zone, among single-building plots above $2{,}000\,\mathrm{m}^2$ whose footprint lies inside the site and covers at most half of it, with site circularity at least $0.5$ and at least ten neighbours within $100\,\mathrm{m}$.
Each building receives local weather, a DOE prototype program~\cite{doecommercialprototypes} and an ASHRAE~90.1-2019 construction set~\cite{ashrae9012019}; selected program and construction parameters are scaled by 15--30\%, and one tenth of the buildings keep the prototype values.
Each retained massing is then perturbed into ten valid shapes that stay inside the site and within $2\%$ of its floor area; EnergyPlus and Radiance evaluate the twelve metrics, and we keep the $100$ sites that are difficult on a metric and vary across those shapes by at least the median, so the conditions are demanding while the form still has room to improve them.
Professional architects then write, for each site, a concept for a building that could stand there, using its function, country, construction material, and a rendering of the site with its surroundings; the building that occupies the site in the dataset is withheld, so the brief is limited to the architect's own imagination.

\paragraph{Evaluation metrics.}
Evaluation uses the twelve performance metrics of Section~\ref{sec:surrogates}, averaged over valid results.
Shape and text alignment use eight shared views, and CLIP is the mean cosine similarity of Jina-CLIP-v1~\cite{koukounas2024jinaclip} between the full brief and these views, multiplied by 100.
Fr\'echet distance (FD)~\cite{heusel2017fid} and kernel distance (KD)~\cite{binkowski2018kid} compare these views with $80{,}000$ views of $10{,}000$ buildings from the benchmark regions, kept by the quality classifier of Section~\ref{sec:diffusion} at scores of at least $0.9$ and sampled uniformly in geometry, using 2{,}048-dimensional FID-Inception features and 768-dimensional DINOv2 ViT-B/14 features~\cite{oquab2024dinov2}.

\subsection{Baselines}
\label{sec:baselines}

\paragraph{Text-to-3D baselines.}
On the same full briefs we compare DRAFTER with AR3D-R1, SAR3D, pretrained TRELLIS-text-large, Shap-E, LGM, GaussianCube and OctGPT (Table~\ref{tab:comparison}).
Each generator receives the brief and returns one mesh.
We also include the TRELLIS checkpoint used in the first stage of our pipeline.

\paragraph{Optimization baselines.}
On the same tasks we compare DRAFTER with adapted Text2BIM~\cite{du2024text2bim} and EvoMass~0.4.3 (Table~\ref{tab:comparison}).
Both methods score candidates with the surrogates of Section~\ref{sec:surrogates} and stop after $900$ seconds.
Text2BIM keeps its agent roles and code repair, replaces its modelling software with extrusion editing and geometric checks, and runs every role with GPT-6.1 Terra at medium reasoning effort.
EvoMass uses the same relative improvement objective, with a site prism in place of the initial massing $B_0$: the site outline scaled about its centroid and extruded to the target area.

\section{Results}
\label{sec:results}

\subsection{Generation Results}
\label{sec:generation_results}

\paragraph{Text alignment and shape quality.}
Table~\ref{tab:comparison} shows that DRAFTER achieves the lowest FD and KD in both feature spaces.
Pretrained TRELLIS is best on CLIP at $16.93$, and DRAFTER at $14.40$ trails TRELLIS, Text2BIM ($15.01$) and AR3D-R1 ($14.84$).

\begin{table}[!t]
    \centering
    \caption{\textbf{Text alignment and shape quality.}
DRAFTER is best on FD and KD and trails on CLIP.}
    \label{tab:comparison}
    \resizebox{\columnwidth}{!}{
    \setlength{\tabcolsep}{1.5pt}
    \begin{tabular}{lccccc}
        \toprule
        \textbf{Method}
            & $\textbf{CLIP}\!\uparrow$
            & $\textbf{FD}_\textbf{incep}\!\downarrow$
            & $\textbf{KD}_\textbf{incep}\!\downarrow$
            & $\textbf{FD}_\textbf{dinov2}\!\downarrow$
            & $\textbf{KD}_\textbf{dinov2}\!\downarrow$ \\
        \midrule
        AR3D-R1 & 14.84 & 180.74 & 0.161 & 1502.33 & 21.01 \\
        SAR3D & 9.78 & 187.84 & 0.163 & 1749.23 & 21.47 \\
        TRELLIS & \textbf{16.93} & 107.05 & 0.068 & 1202.42 & 12.22 \\
        TRELLIS (tuned) & 12.25 & 91.84 & 0.055 & 834.54 & 10.49 \\
        Shap-E & 12.22 & 135.31 & 0.091 & 1570.75 & 16.38 \\
        LGM & 7.46 & 187.95 & 0.162 & 2031.00 & 25.13 \\
        GaussianCube & 7.77 & 238.25 & 0.238 & 2062.06 & 28.50 \\
        OctGPT & 9.27 & 120.11 & 0.082 & 1349.43 & 14.65 \\
        Text2BIM & \underline{15.01} & \underline{61.87} & \underline{0.031} & \underline{468.66} & \underline{4.57} \\
        EvoMass & -- & 94.06 & 0.066 & 799.62 & 12.24 \\
        \textbf{Drafter (Ours)} & 14.40 & \textbf{36.58} & \textbf{0.011} & \textbf{263.71} & \textbf{1.82} \\
        \bottomrule
    \end{tabular}}
\end{table}

\begin{table}[!t]
    \centering
    \caption{\textbf{Building performance.}
DRAFTER leads on EUI, heating, carbon, heating peak, UDI and sDA.}
    \label{tab:performance}
    \resizebox{\columnwidth}{!}{
    \setlength{\tabcolsep}{1.5pt}
    \begin{tabular}{lcccccccccccc}
        \toprule
        \textbf{Method}
            & $\textbf{EUI}\!\downarrow$
            & $\textbf{Ht}\!\downarrow$
            & $\textbf{Cl}\!\downarrow$
            & $\textbf{Cn}\!\downarrow$
            & $\textbf{HP}\!\downarrow$
            & $\textbf{CP}\!\downarrow$
            & $\textbf{PMV}\!\downarrow$
            & $\textbf{PPD}\!\downarrow$
            & $\textbf{Oh}\!\downarrow$
            & $\textbf{UDI}\!\uparrow$
            & $\textbf{sDA}\!\uparrow$
            & $\textbf{ASE}\!\downarrow$ \\
        \midrule
        Text2BIM & 343.73 & 89.92 & \underline{136.19} & 100.68 & 1233.49 & 1404.39 & \textbf{0.436} & \textbf{15.88} & \textbf{110.09} & \underline{0.613} & \underline{0.593} & 0.282 \\
        EvoMass & \underline{339.94} & \underline{85.78} & \textbf{133.77} & \underline{99.84} & \underline{1196.07} & \textbf{1341.27} & 0.449 & 15.98 & 112.27 & 0.593 & 0.514 & \textbf{0.227} \\
        \textbf{Drafter (Ours)} & \textbf{336.67} & \textbf{80.49} & 138.83 & \textbf{99.56} & \textbf{1047.99} & \underline{1356.59} & \underline{0.445} & \underline{15.90} & \underline{111.74} & \textbf{0.657} & \textbf{0.650} & \underline{0.272} \\
        \bottomrule
    \end{tabular}}
\end{table}

\vspace{-1.1em}
\paragraph{Building performance.}
Table~\ref{tab:performance} reports the methods whose generation uses the technical conditions and targets building performance.
DRAFTER leads on EUI, heating intensity, carbon intensity and heating peak, and attains the highest UDI and sDA.
It is second on the cooling peak and ASE behind EvoMass, and on PMV, PPD and overheating behind Text2BIM, while on cooling intensity it trails both, with EvoMass first and Text2BIM second.

\begin{figure*}[t]
    \centering
    \includegraphics[width=\textwidth]{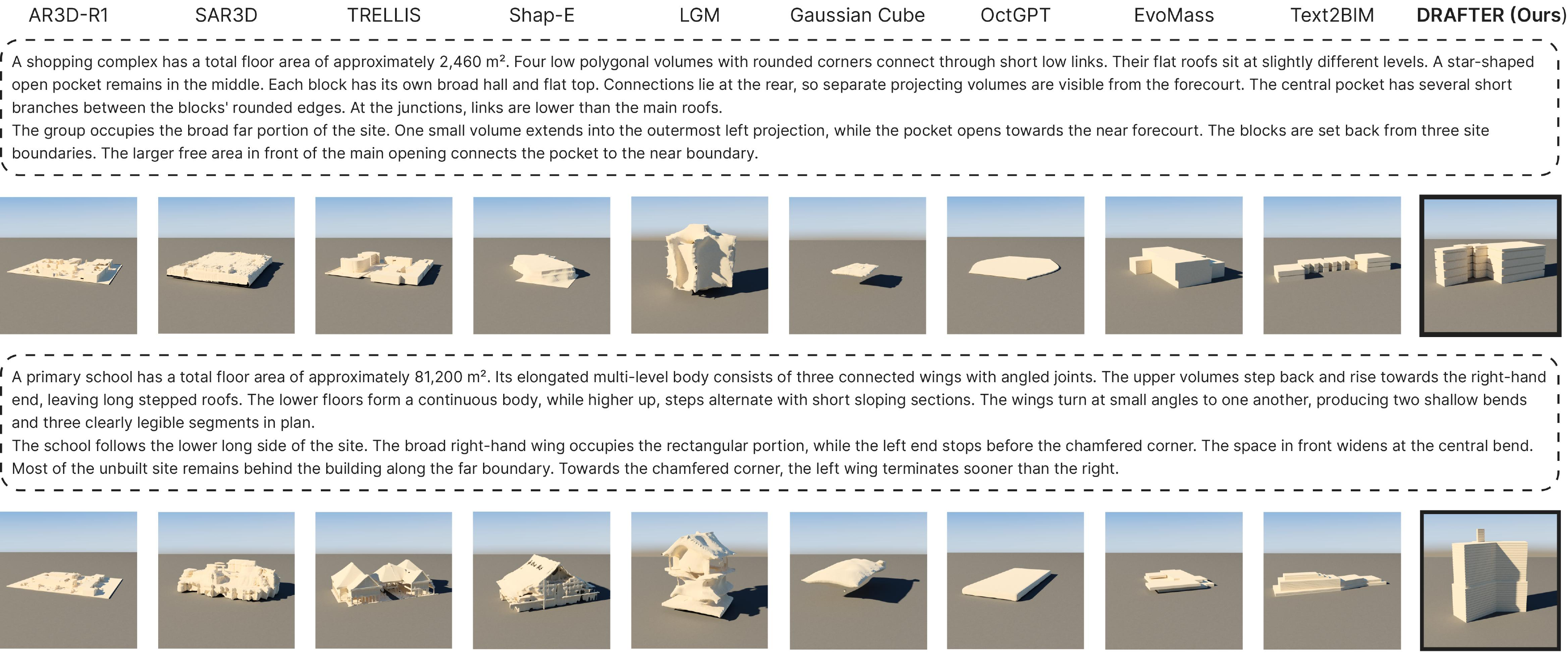}
    \caption{\textbf{Qualitative comparison on selected benchmark briefs.}
    Each row reproduces the full benchmark prompt.
    Each row uses the same camera index across methods, with independently framed meshes.
    Drafter includes parametrization and optimization; EvoMass is a non-text baseline.}
    \label{fig:generation_comparison}
\end{figure*}

\vspace{-1.1em}
\paragraph{Qualitative comparison.}
Figure~\ref{fig:generation_comparison} shows a qualitative comparison of the methods' generations on several examples.
Text-to-3D generators produce noisy and irregular objects, except TRELLIS, whereas DRAFTER produces regular and expressive architectural forms, as do Text2BIM and EvoMass.
On these examples DRAFTER captures the intent of the architectural description, as does Text2BIM, whereas EvoMass is not conditioned on the text.

\FloatBarrier

\subsection{Ablation Studies}
\label{sec:ablations}

\begin{figure}[htbp]
	\centering
	\includegraphics[width=\columnwidth]{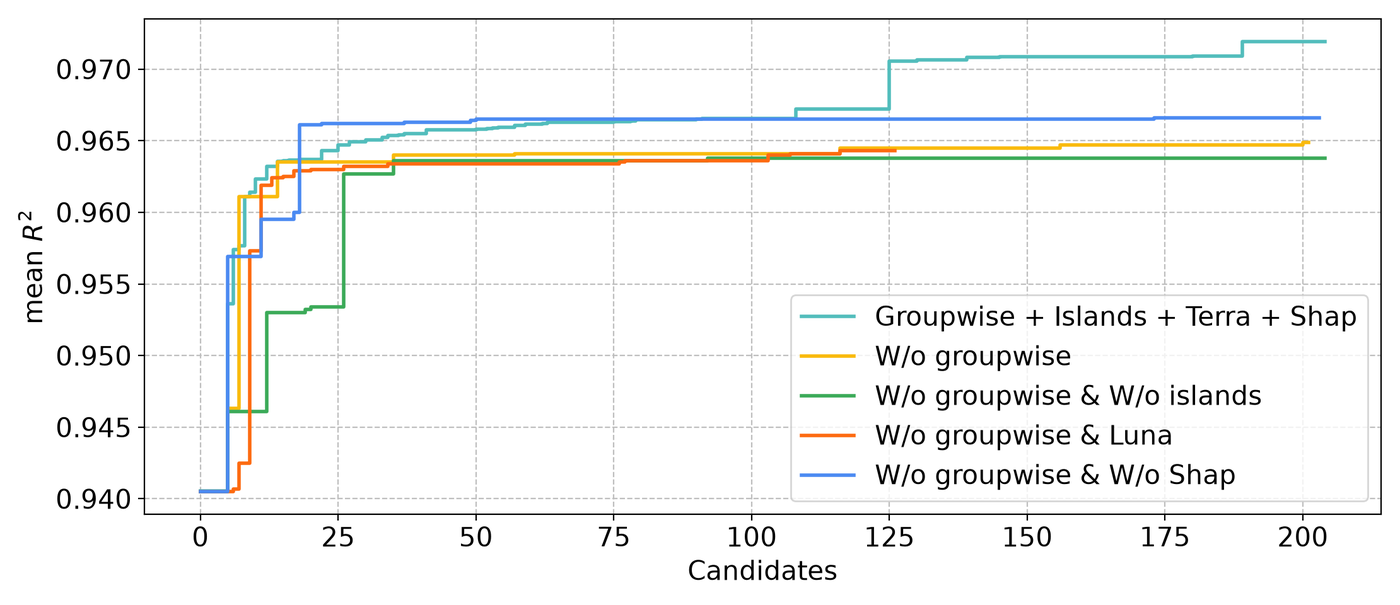}
	\caption{\textbf{Evolution configuration.}
Best-so-far mean validation $R^2$; the full setup outperforms the ablation alternatives.}
	\label{fig:ablation-evolution}
\end{figure}

\paragraph{Evolution configuration.}
Figure~\ref{fig:ablation-evolution} shows best-so-far fitness for GigaEvo setups that evolve the surrogate feature programs.
The groupwise setup with islands, Terra and SHAP feedback reaches the best final fitness and still gains substantially around candidate 125, when the joint-target runs have largely plateaued.
Dropping SHAP feedback speeds early joint-target progress and gives the strongest alternative frontier.
The island, model and SHAP-feedback ablations omit groupwise evolution and apply only to that setting.

\setlength{\intextsep}{3pt plus 2pt minus 2pt}
\setlength{\textfloatsep}{3pt plus 2pt minus 2pt}

\paragraph{Surrogate prediction accuracy.}
We compare how accurately the surrogate variants approximate building performance.
Table~\ref{tab:surrogate-r2} reports the mean 5-fold cross-validated $R^2$ on the training set of Section~\ref{sec:surrogates}.
Full dominates: it is best on eight targets and second on cooling, the cooling peak, PMV and ASE.
Evo leads on cooling, the cooling peak and ASE, and is second on the eight targets led by Full.
Optuna is best only on PMV, while Base stays behind both evolved setups on every target.

\begin{table}[H]
	\centering
	\caption{\textbf{Surrogate ablation of the training setup.} Mean 5-fold $R^{2}$ on the training set of Section~\ref{sec:surrogates}. Base uses the initial evolution programs. Optuna keeps those features and applies our Optuna training setup. Evo uses evolved features without Optuna. Full combines evolved features with Optuna.}
	\vspace{-6pt}
	\resizebox{\columnwidth}{!}{
	\setlength{\tabcolsep}{1.5pt}
	\begin{tabular}{@{}lcccccccccccc@{}}
		\toprule
		& EUI$\uparrow$ & Ht$\uparrow$ & Cl$\uparrow$ & Cn$\uparrow$ & HP$\uparrow$ & CP$\uparrow$ & PMV$\uparrow$ & PPD$\uparrow$ & Oh$\uparrow$ & UDI$\uparrow$ & sDA$\uparrow$ & ASE$\uparrow$ \\
		\midrule
		Base & 0.9981 & 0.9851 & 0.9932 & 0.9984 & 0.9374 & 0.9269 & 0.9614 & 0.9776 & 0.9702 & 0.9076 & 0.9405 & 0.9100 \\
		Optuna & 0.9988 & 0.9870 & 0.9929 & 0.9983 & 0.9405 & 0.9365 & \textbf{0.9723} & 0.9784 & 0.9725 & 0.9053 & 0.9430 & 0.9035 \\
		Evo & \underline{0.9989} & \underline{0.9929} & \textbf{0.9958} & \underline{0.9990} & \underline{0.9930} & \textbf{0.9901} & 0.9640 & \underline{0.9801} & \underline{0.9733} & \underline{0.9486} & \underline{0.9669} & \textbf{0.9396} \\
		\textbf{Full} & \textbf{0.9990} & \textbf{0.9950} & \underline{0.9956} & \textbf{0.9991} & \textbf{0.9935} & \underline{0.9899} & \underline{0.9707} & \textbf{0.9855} & \textbf{0.9754} & \textbf{0.9511} & \textbf{0.9675} & \underline{0.9238} \\
		\bottomrule
	\end{tabular}
	}
	\vspace{-8pt}
	\label{tab:surrogate-r2}
\end{table}

\paragraph{Surrogates in downstream optimization.}
Table~\ref{tab:surrogates} evaluates the physical performance of designs obtained with these surrogate variants.
Evo achieves the best result on seven of the twelve metrics, including EUI, heating, carbon intensity, both peak loads, UDI and ASE.
However, Full yields the lowest PPD and overheating, while Optuna obtains the best cooling, PMV and sDA, and Base places second on cooling and PMV.
Higher predictive accuracy therefore does not imply better optimized designs for every objective.

\begin{table}[H]
	\centering
	\caption{\textbf{Full-method ablation of the surrogate variant.}
Physical performance of designs optimized with each surrogate variant.}
	\vspace{-6pt}
	\resizebox{\columnwidth}{!}{
	\setlength{\tabcolsep}{1.5pt}
	\begin{tabular}{@{}lcccccccccccc@{}}
		\toprule
		& EUI$\downarrow$ & Ht$\downarrow$ & Cl$\downarrow$ & Cn$\downarrow$ & HP$\downarrow$ & CP$\downarrow$ & PMV$\downarrow$ & PPD$\downarrow$ & Oh$\downarrow$ & UDI$\uparrow$ & sDA$\uparrow$ & ASE$\downarrow$ \\
		\midrule
		Base & 339.47 & 83.58 & \underline{138.17} & 100.06 & 1068.04 & 1358.58 & \underline{0.443} & 16.08 & 114.54 & 0.645 & 0.648 & 0.289 \\
		Optuna & 339.05 & 83.31 & \textbf{137.73} & 99.95 & 1057.49 & \underline{1348.87} & \textbf{0.443} & 16.04 & 112.96 & 0.655 & \textbf{0.662} & 0.284 \\
		Evo & \textbf{335.73} & \textbf{79.42} & 139.11 & \textbf{99.39} & \textbf{1032.26} & \textbf{1342.02} & 0.446 & \underline{15.91} & \underline{112.49} & \textbf{0.665} & \underline{0.658} & \textbf{0.262} \\
		\textbf{Full} & \underline{336.67} & \underline{80.49} & 138.83 & \underline{99.56} & \underline{1047.99} & 1356.59 & 0.445 & \textbf{15.90} & \textbf{111.74} & \underline{0.657} & 0.650 & \underline{0.272} \\
		\bottomrule
	\end{tabular}
	}
	\vspace{-8pt}
	\label{tab:surrogates}
\end{table}

\begin{figure}[htbp]
	\centering
	\includegraphics[width=\columnwidth]{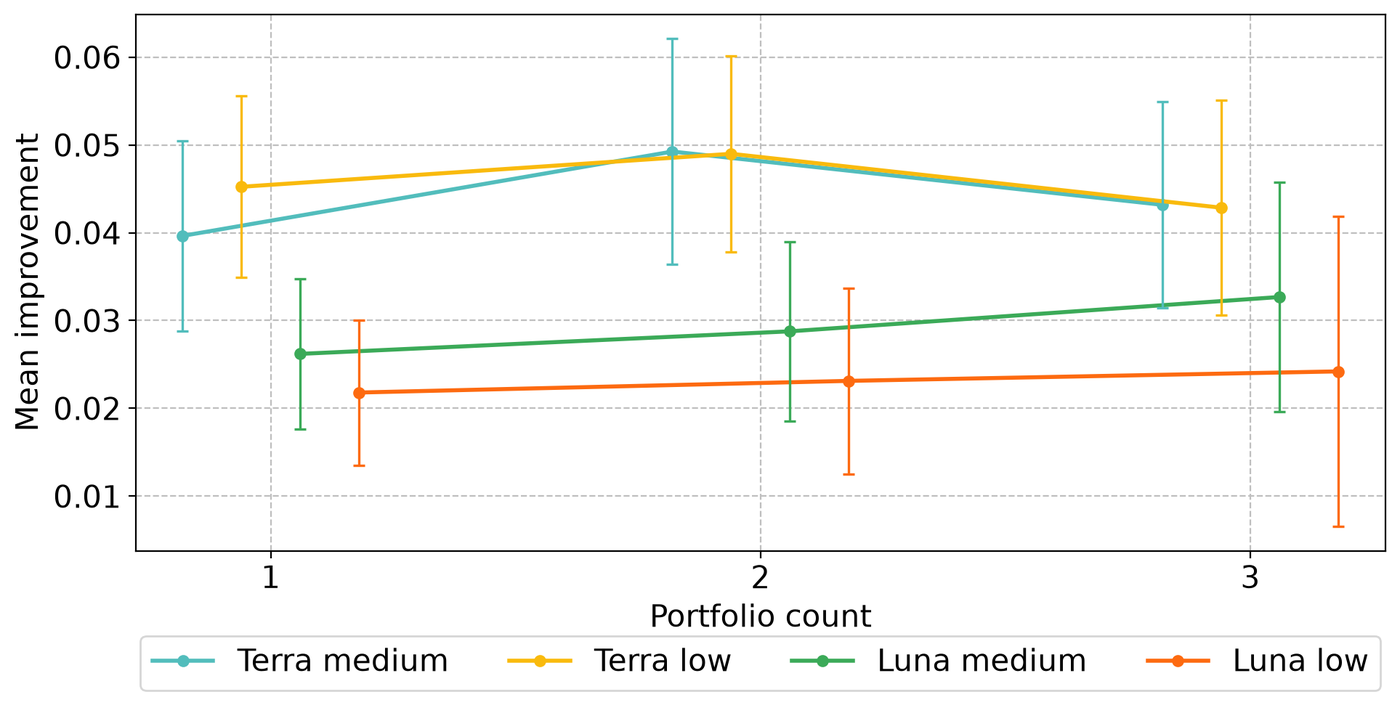}
	\caption{\textbf{Parameterizing model and portfolio.}
Mean improvement over the base diffusion form by model and portfolio count.}
	\label{fig:ablation-portfolio}
\end{figure}

\paragraph{Parameterizing model and portfolio.}
Figure~\ref{fig:ablation-portfolio} shows how mean improvement varies with portfolio count for Terra and Luna at medium and low reasoning.
A larger portfolio helps on average, but the gain is small and not statistically clear.
From two to three, improvement does not rise: Terra falls back, and Luna's slight rise is noise.
Changing the model moves the result more than the reasoning level, with Terra above Luna at every count and medium and low reasoning close within each model.

\setlength{\intextsep}{2pt plus 1pt minus 1pt}
\setlength{\abovecaptionskip}{1pt}

\begin{figure}[htbp]
	\centering
	\includegraphics[width=\columnwidth]{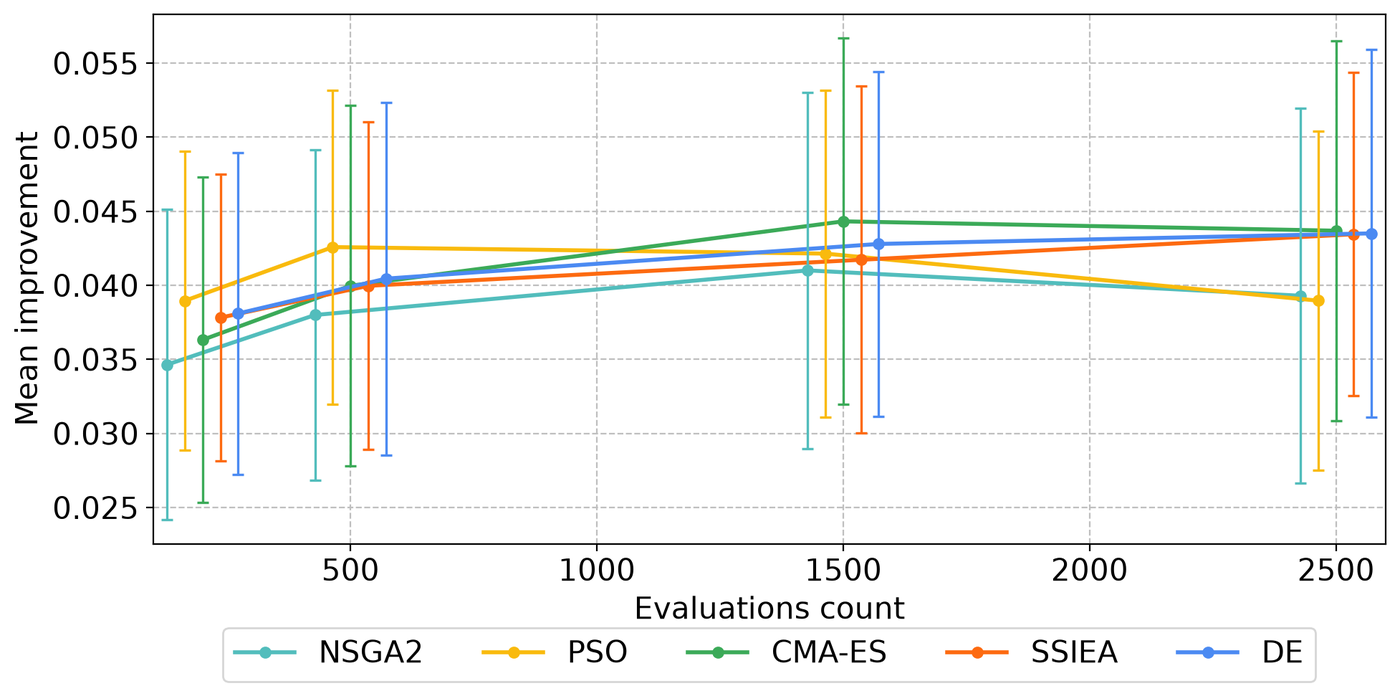}
	\caption{\textbf{Search algorithm and budget.}
Mean improvement over the base diffusion form by algorithm and evaluation budget.}
	\label{fig:ablation-algorithm}
\end{figure}

\paragraph{Search algorithm and budget.}
Figure~\ref{fig:ablation-algorithm} compares the method across search algorithms and evaluation budgets.
Mean improvement grows with the budget on average, from the shortest runs through 1500 evaluations.
By 2500 evaluations that gain has largely faded, and the curves have levelled off.
The algorithms remain statistically close throughout, so the method applies with the other optimizers as well.

\setlength{\intextsep}{2pt plus 1pt minus 1pt}
\setlength{\abovecaptionskip}{1pt}

\FloatBarrier

\section{Conclusion}
\label{sec:conclusion}
We presented DRAFTER, connecting text-guided diffusion, LLM geometric repair and reparameterization, and performance refinement with evolved surrogates.
Our benchmark leads on shape distances, EUI, heating, carbon, heating peak and daylight, with trade-offs on cooling and comfort.
Semantic fidelity and the transfer from surrogate accuracy to optimized designs remain limitations.
The resulting architectural controls support design exploration and further revisions guided by quantitative performance feedback.

\clearpage
\section*{LLM Usage Statement}
We used OpenAI's ChatGPT (GPT) to obtain reviewer-style feedback on substantial portions of the manuscript.
We used OpenAI Codex and Cursor to refine author-produced work on writing, code and implementation, figures and diagrams, dataset preparation, and research ideas, hypotheses, claims and conclusions.
We also used these tools to generate material for the related-work discussion and citations, which the authors reviewed.

For dataset preparation, Qwen3.6-35B-A3B drafted geometry-grounded training captions, and Codex translated the Russian benchmark briefs into English with review by the brief authors. Qwen3.8-27B reformatted all 100 briefs for a supplementary diffusion experiment.
GPT-6.1 Terra repaired geometry, generated reparameterization programs and surrogate feature-program mutations, and powered the adapted Text2BIM baseline. We tested GPT-6 Luna in the reparameterization and feature-evolution ablations.
The authors take full responsibility for all submitted content.
{
    \small
    \bibliographystyle{ieeenat_fullname}
    \bibliography{main,diffusion,related}
}

\clearpage
\appendix
\maketitlesupplementary
\section{Additional Text-to-3D Details}
\label{sec:diffusion_supplement}

TRELLIS predicts a grid of occupied surface cells (sparse structure, SS), then features on those cells (structured latents, SLat). A frozen decoder turns the features into a mesh.

\subsection{Dataset curation and target qualification}
\label{sec:supp_diffusion_captions}

\paragraph{Source selection.}
After excluding DRAFT-Bench regions, we sample 9.14M of 435.2M eligible records, drawing from common and candidate rare forms. The \emph{Good} label denotes forms the annotators wanted the generator to produce. A classifier cutoff of $0.60$, geometry checks and deduplication yield 1.694M unique forms. The release includes one million training sources and 5,000 reserved forms.

Automatic caption checks pass 926,063 training sources. Geographic, text and geometry screening leaves 851,466 candidates, each with a footprint connected by edges and at least $90\%$ coverage by labeled parts. The screening counts in Fig.~\ref{fig:diffusion_training} refer to buildings, each with three caption levels.

\paragraph{Evaluation splits.}
The 5,000-form reserve is a source-release split. Diffusion holds out disjoint location groups from training, yielding 440 validation buildings for checkpoint and conditioning probes and 424 test buildings for a geographic checkpoint comparison. These include 3 and 7 buildings from the source reserve, respectively. DRAFT-Bench supplies 100 architect-authored design briefs for end-to-end evaluation (Sec.~\ref{sec:evaluation_details}). Its image-distribution metrics use a pooled reference of 10,000 buildings from the benchmark regions (Sec.~\ref{sec:evaluation_suppl}).

\begin{table}[t]
\centering
\caption{\textbf{Training buildings by family.} Source train counts the release candidates. Qualified train counts the buildings used for full-cohort adaptation. Courtyard takes precedence over height variation. Near-box forms fill at least $98\%$ of their oriented bounding prism.}
\label{tab:supp_diffusion_families}
\small
\setlength{\tabcolsep}{4pt}
\begin{tabular}{@{}lrr@{}}
\toprule
Family & Source train & Qualified train \\
\midrule
Near-box & 100,000 (10.0\%) & 85,454 (11.7\%) \\
Other uniform-height & 371,726 (37.2\%) & 322,586 (44.2\%) \\
Height-varying & 391,121 (39.1\%) & 251,520 (34.4\%) \\
Courtyard & 137,153 (13.7\%) & 70,706 (9.7\%) \\
\midrule
Total & 1,000,000 & 730,266 \\
\bottomrule
\end{tabular}
\end{table}

\begin{figure}[H]
\centering
\includegraphics[width=\columnwidth]{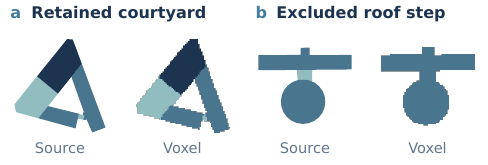}
\caption{\textbf{Surface-voxel qualification.}
Voxel plans color the highest occupied cell by roof level. The courtyard from Fig.~\ref{fig:diffusion_training} keeps its opening and three roof levels. The excluded case loses a shallow roof step.}
\label{fig:supp_voxel_qualification}
\end{figure}

\paragraph{Voxel targets.}
We center and uniformly scale each building before voxelizing its surface on a $64^3$ grid. We check extents, global ratios, roof levels and projected courtyard holes to preserve captioned geometry (Table~\ref{tab:supp_geometry_rules}, Fig.~\ref{fig:supp_voxel_qualification}). We remove duplicates within training and matches to either geographic holdout under four right-angle rotations about the vertical axis. Of 121,200 rejected candidates, 89,904 first fail the $H/L$ check. Table~\ref{tab:supp_diffusion_families} reports the 730,266 retained buildings by family.

\subsection{Geometric annotation and captions}
\label{sec:supp_geometric_annotation}

We use $H$ for total building height and $L\geq W$ for the length and width of the aligned footprint bounding rectangle.

\paragraph{Exposed parts.}
At each extrusion top, subtracting the occupied plan just above from the plan just below gives the exposed roof. We split it into rectangles and residual polygons (Table~\ref{tab:supp_geometry_rules}). Compact parts with slanted edges may stay whole, small residuals may share a same-height neighbor's label, and bridges stay separate.
For a part with area $A_i$, roof elevation $z_i$ and bounds $\ell_i\geq w_i$, we record
\begin{equation}
\mathbf d_i=\left(\frac{A_i}{A_F},\frac{z_i-z_{\min}}{H},\frac{\ell_i}{w_i},\frac{A_i}{\ell_iw_i}\right),
\label{eq:part_descriptors}
\end{equation}
where $A_F$ is the total footprint area.

\begin{table}[t]
\centering
\caption{\textbf{Annotation and target-filtering settings.} Ratio errors are absolute changes from source values. Roof and hole checks apply when the feature is present in the source. Counted roof levels occupy at least $0.3\%$ of the target footprint cells.}
\label{tab:supp_geometry_rules}
\small
\setlength{\tabcolsep}{3pt}
\begin{tabularx}{\columnwidth}{@{}>{\raggedright\arraybackslash}X>{\raggedright\arraybackslash}p{0.48\columnwidth}@{}}
\toprule
Rule & Setting \\
\midrule
Minimum exposed roof area & $0.3\%$ of footprint, except highest roof \\
Whole-region rectangle fill & $\geq0.94$ \\
Rectangle search grid & 48 cells on longest side \\
Min. rectangle / leftover area & $2.5\%$ / $0.8\%$ of footprint \\
Maximum retained parts & 10, including highest roof \\
\midrule
Target span in each axis & $\geq2$ cells \\
Target $H/L$ error & $\leq\max(0.02,0.1H/L)$ \\
Target $L/W$ error & $\leq\max(0.05,0.1L/W)$ \\
Unequal-height source & $\geq2$ significant roof levels \\
Courtyard source & $\geq1$ projected hole ($\geq4$ cells) \\
\bottomrule
\end{tabularx}
\end{table}

\paragraph{Attachment position and openings.}
We measure the offset from the part centroid to the shared boundary's center, dividing each component by the corresponding half-span. An absolute width component above $0.75$ marks a long-side attachment. Otherwise, the same threshold along length marks an end attachment. The sign identifies the face. Long sides are flush when their short-axis bounds differ by less than $0.015L$. Courtyards pass through the building. Recesses have a floor, with depth measured as the rim-to-floor drop divided by $H$.

In Fig.~\ref{fig:diffusion_training}(b--e), ten source extrusions form one connected building with five labeled parts. Connector P6 joins wings P3 and P4, whose axes differ by $54.4^\circ$. The L1 caption includes the measured $H/L$ of $0.209$. The L3 excerpt gives the courtyard spans of $0.42L$ and $0.41W$.

\begin{figure*}[t]
\centering
\includegraphics[width=\textwidth]{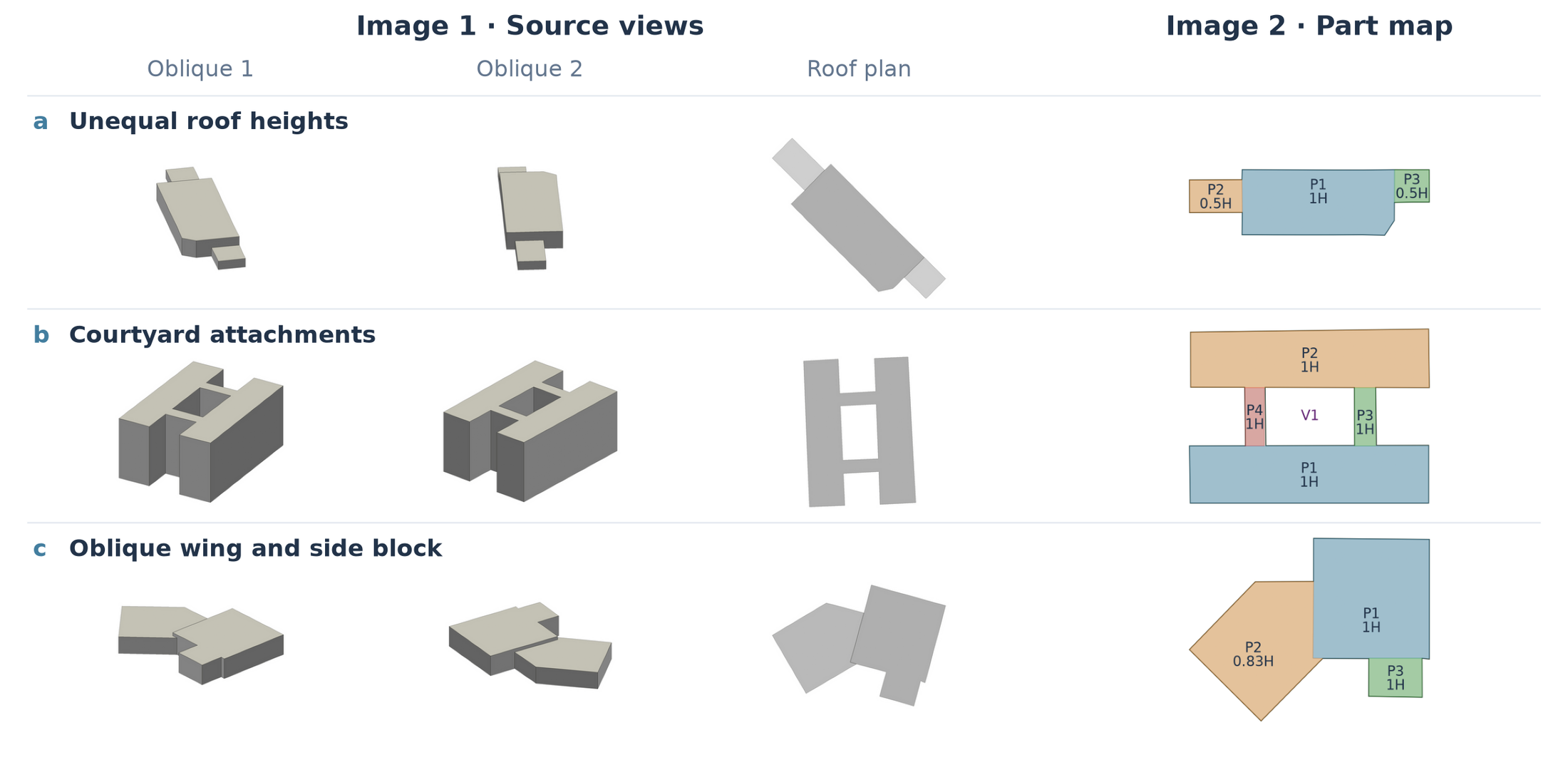}
\caption{\textbf{Visual inputs for geometry-grounded captioning.}
Each row shows the two saved Qwen inputs, cropped with enlarged part-map labels. P labels give part IDs and roof elevations relative to $H$. V1 in (b) marks the through-courtyard.}
\label{fig:supp_geometry}
\end{figure*}

\paragraph{Captioning.}
Qwen3.6-35B-A3B receives instructions, two PNGs (three views and a labeled part map), and scene JSON with matched IDs, proportions, roof heights, attachments and openings (Fig.~\ref{fig:supp_geometry}). It returns short, medium and detailed descriptions and \texttt{measure\_parts}, the IDs for optional part ratios. Code resolves references and inserts measurements. In Fig.~\ref{fig:supp_geometry}(b), Qwen describes two parallel bars joined by two crosspieces. Code reads opening $V_1$ as $0.3723L$ by $0.3356W$ and adds ``The enclosed courtyard spans about 0.37 of the overall length and 0.34 of the width.''

The three source-caption levels increase in detail. L1 gives composition and $H/L$, L2 adds relative roof heights and $L/W$, and L3 details attachments, part proportions and openings. Their Long-CLIP budgets are 77/248/248 tokens. Global ratios use three significant digits, and selected part ratios and heights use two. Invalid references and detected attachment contradictions trigger retries, and optional part-ratio sentences can be dropped to fit the budget. The pass count reflects these automatic checks.

\subsection{Conditioning on optional building proportions}
\label{sec:supp_numeric_conditioning}

The SS ratio adapter reads positive values from two caption templates, \emph{Its height is about $r$ of its plan length} and \emph{The plan length-to-width ratio is about $r$:1}. Part relations and openings enter through the text encoder.

\paragraph{Presence flags and log-ratios.}
The mask $m_i$ is one when the parser finds ratio $r_i$ and zero otherwise. We encode a supplied ratio as $x_i=\log r_i$ and use zero for a missing ratio. The mask distinguishes a square plan, $(x_2,m_2)=(0,1)$, from an unspecified plan ratio, $(0,0)$. Logarithms give equal proportional changes equal spacing. Doubling $H/L$ always adds $\log 2$.

\paragraph{Sinusoidal features and denoiser modulation.}
Sine and cosine together locate the ratio within each cycle. Low frequencies vary slowly with the log-ratio and high frequencies vary quickly. Keeping $x_i$ distinguishes values that share a phase across cycles~\cite{tancik2020fourier}. Our ablations test the full adapter, leaving the contribution of the sinusoids unresolved.

\begin{figure}[t]
\centering
\includegraphics[width=\columnwidth]{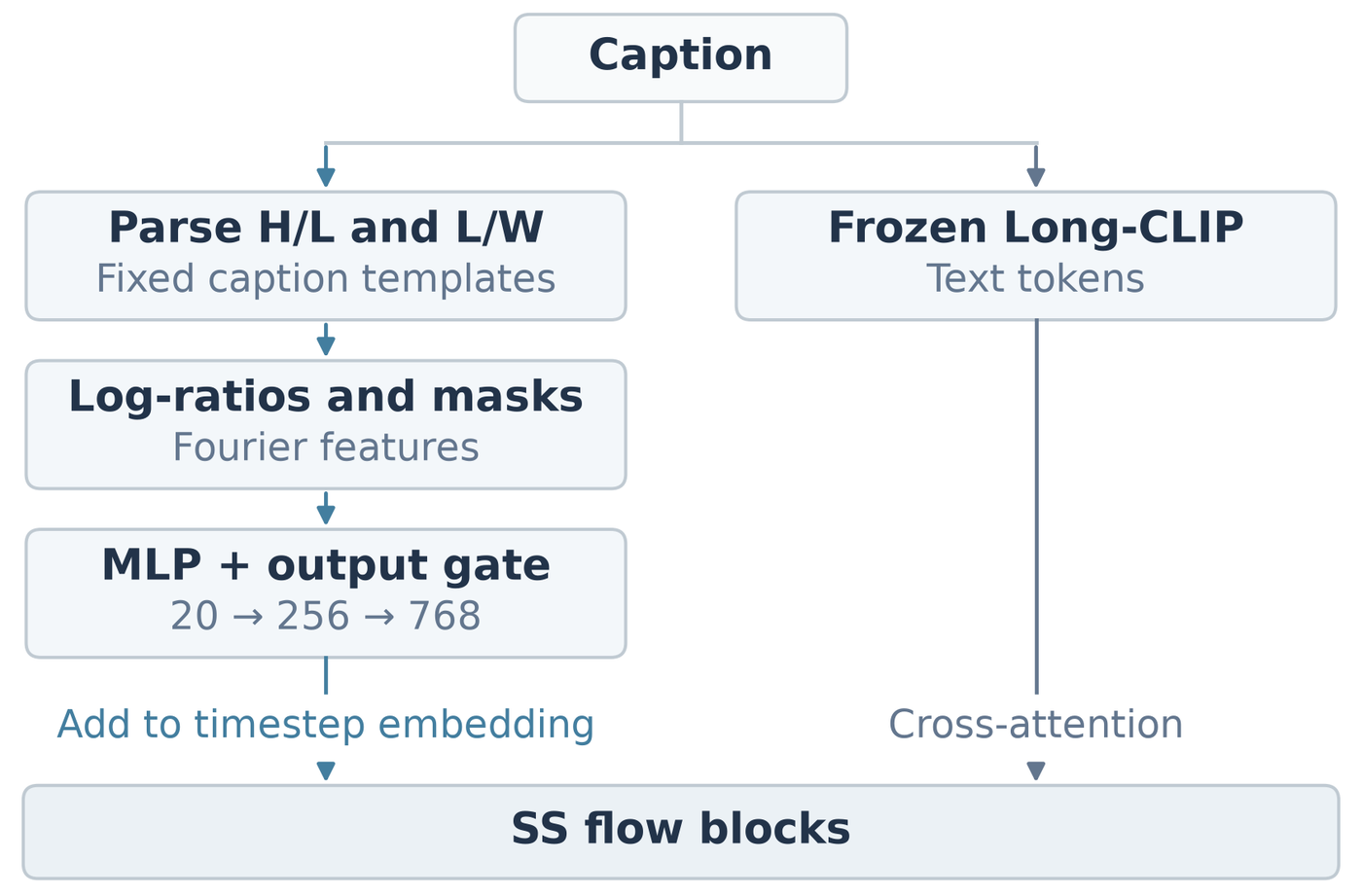}
\caption{\textbf{Two conditioning paths for sparse structure.} A ratio can modulate the flow blocks when the parser recognizes its template. The caption still enters the text encoder when both ratio flags are zero.}
\label{fig:supp_numeric_adapter}
\end{figure}

For each $f\in\{\sin,\cos\}$, we compute
\begin{equation}
 \phi_f=\bigl[m_i f(\omega x_i)\bigr]_{i=1,2;\,\omega\in\Omega},
 \qquad \Omega=(0.5,1,2,4).
\end{equation}
Masking zeros the sinusoidal features for a missing ratio, including cosine terms that would otherwise equal one. Two log-ratios, two masks and sixteen sinusoidal features feed a two-layer MLP with a 256-unit SiLU hidden layer.
\begin{equation}
 \Delta=\max_i(m_i)\,\operatorname{MLP}_{20\rightarrow256\rightarrow768}(x,m,\phi_{\sin},\phi_{\cos}).
\end{equation}
We add $\Delta$ to the noise-level embedding that modulates the SS blocks, giving all spatial tokens the same signal at each step. Long-CLIP text enters through cross-attention (Fig.~\ref{fig:supp_numeric_adapter}). A zero-initialized output layer preserves the starting denoiser response, and the output gate keeps $\Delta=0$ when both ratios are absent.

\paragraph{Condition dropout.}
Independent ratio dropout ($0.20$ in the full-cohort runs) hides each supplied ratio from the adapter while retaining its text. Joint dropout clears both flags and replaces the caption with empty text (the null condition). During sampling, classifier-free guidance amplifies the difference between the caption-conditioned and null predictions.

\subsection{Training schedule and settings}
\label{sec:supp_diffusion_training}

\paragraph{Loss and geometry measures.}
Flow matching predicts the velocity of a noisy latent along its path between data and noise. Velocity mean squared error (MSE) averages squared differences from the target velocity. We evaluate current weights and, where indicated, their exponential moving average (EMA).
For the caption-policy comparison in Fig.~\ref{fig:supp_caption_comparison}, let $P_i$ and $S_i$ be the sets of plan cells obtained by vertically projecting the predicted and source $64^3$ surface grids for building $i$. We report
\begin{equation}
\begin{aligned}
\mathrm{IoU}_{\mathrm{footprint}}
  &= \frac{1}{N}\sum_{i=1}^{N} \frac{|P_i\cap S_i|}{|P_i\cup S_i|}, \\
\mathrm{MAE}_r
  &= \frac{1}{|\mathcal I_r|}\sum_{i\in\mathcal I_r}|\hat r_i-r_i|,
  \qquad r\in\{H/L,L/W\}.
\end{aligned}
\label{eq:supp_ss_metrics}
\end{equation}
Here $N=16$ per caption level and checkpoint. The predicted ratio $\hat r_i$ uses the occupied height span and the side lengths $L\geq W$ of the minimum-area rectangle enclosing the projected cells. The target $r_i$ is the ratio parsed from the caption. The set $\mathcal I_r$ includes only nonempty predictions whose captions specify $r$.

For converted extrusions, volume IoU uses solid volumes. When a comparison uses source geometry as the ratio target, we use the source ratio in the absolute error. Opening recall is the fraction of sources with a projected opening whose predicted footprint also has one.

\begin{figure*}[!t]
\centering
\includegraphics[width=0.80\textwidth]{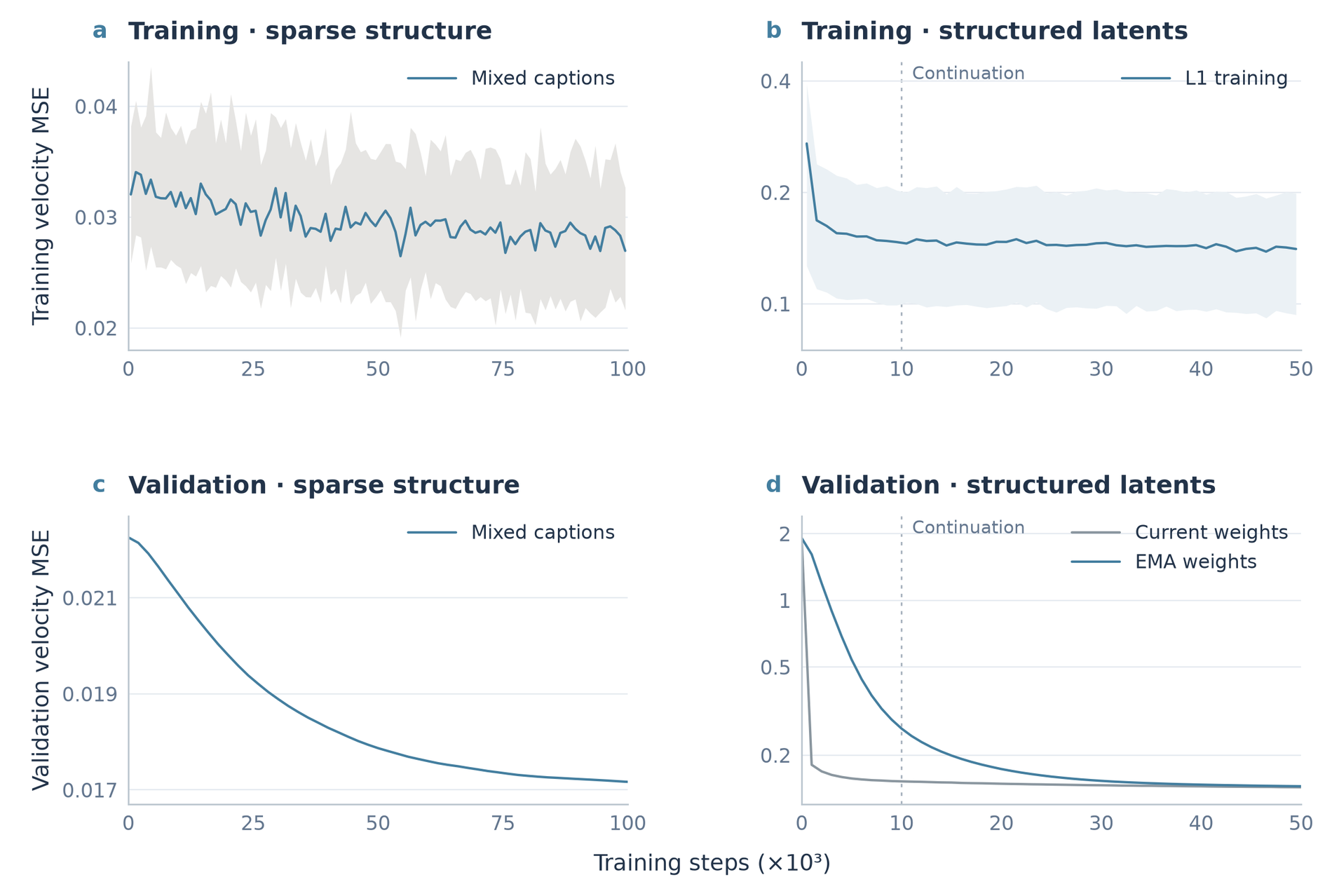}
\caption{\textbf{Training and validation losses during adaptation.}
Training losses are rank-zero velocity MSE means in 1K-step bins. Shading spans the 10th--90th percentiles. Validation uses fixed noise at $t=0.2,0.5,0.8$ with dropout off. SS shows the mixed-caption run after the 13K pilot, with EMA weights and L1 validation captions. SLat uses log scales, and the dashed line marks constant learning rate from 10K.}
\label{fig:supp_diffusion_training}
\end{figure*}

\subsubsection{Preliminary sparse-structure runs}

\paragraph{2K steps, numeric conditioning.}
We adapt upstream SS with text alone or text plus ratios on 16,607 buildings. Both runs sample L1/L2/L3 uniformly with frozen Long-CLIP, batch size 64, learning rate $5\times10^{-6}$ and joint dropout $0.10$. On 128 geographic-validation buildings (current weights, paired L3 seeds, guidance 7.5), adding ratios lowers $H/L$ mean absolute error (MAE) from $0.245$ to $0.175$ and raises footprint IoU from $0.515$ to $0.526$. Opening recall falls from 28/32 to 25/32.

\paragraph{1K steps, adapter learning rate.}
Both branches restore the optimizer and EMA of the text-plus-ratio run. Raising the adapter rate from $5\times10^{-6}$ to $10^{-4}$ at fixed backbone rate lowers $H/L$ MAE from $0.141$ to $0.102$ (95\% paired bootstrap interval for the change $[-0.060,-0.021]$). Footprint IoU is $0.550$ and $0.553$.

\paragraph{5K + 5K steps, shared initialization.}
The faster-adapter branch continues for 5K on the same cohort, followed by a 5K geometry-loss trial. On 128 buildings with two seeds each, the added loss gives footprint IoU $0.554$ versus $0.558$ for the control, which supplies the shared 13K checkpoint.

\subsubsection{Full-cohort adaptation}

\paragraph{Sparse structure.}
Each 100K run adapts the 12-block, 768-channel SS flow and ratio adapter from the shared 13K checkpoint. Targets are frozen SS-encoder posterior means on $64^3$ surface grids. Both runs reset optimizer, EMA and sampler and see the same 12.8M building presentations in order. Mixed training draws L1/L2/L3 uniformly. L1-only training uses the same adapter with $H/L$ available. Joint dropout and shared L1 draws leave an expected $0.30+0.70/3\simeq53\%$ of presentations with matching conditioning.

\paragraph{Structured latents.}
SLat adapts the upstream text-conditioned flow on the same cohort using source surface cells while the SS model stays frozen. Inference uses predicted SS cells. At each source cell center we sample and average frozen DINOv2 ViT-L/14 features (four registers) across 24 untextured views ($518\times518$, Fibonacci-sphere radius 2.8, $40^\circ$ field of view). The frozen SLat encoder's posterior means are normalized with upstream channel statistics and cached on first use.

\paragraph{Shared implementation.}
Both stages use flow matching with frozen text encoders and codecs, FP16 blocks, FP32 master weights and AdamW without weight decay (Table~\ref{tab:supp_diffusion_recipe}). We use EMA ($0.9999$ decay) to reduce inference sensitivity to individual updates, taking mixed SS at 100K and SLat at 50K (Fig.~\ref{fig:supp_diffusion_training}).

\begin{table}[t]
\centering
\caption{\textbf{Full-cohort training and generation settings.} Linear warmup precedes cosine decay. At 10K, SLat resumes from full state for 40K steps at the decay floor. Training timesteps are logit-normal with unit standard deviation.}
\label{tab:supp_diffusion_recipe}
\small
\setlength{\tabcolsep}{3pt}
\begin{tabularx}{\columnwidth}{@{}>{\raggedright\arraybackslash}X>{\raggedright\arraybackslash}p{0.31\columnwidth}>{\raggedright\arraybackslash}p{0.23\columnwidth}@{}}
\toprule
Setting & SS & SLat \\
\midrule
Adaptation steps & 100K per policy & 10K + 40K \\
Training captions & Mixed or L1 only & L1 only \\
Frozen text encoder & Long-CLIP & Native CLIP \\
Trainable modules & Flow and adapter & Flow \\
\midrule
Global batch size & 128 & 16 \\
Peak learning rate & $10^{-5}$ & $5\times10^{-6}$ \\
Decay floor & $10^{-6}$ & $10^{-6}$ \\
Warmup steps & 500 & 200 \\
Adapter LR multiplier & $10\times$ & --- \\
Gradient clipping & Adaptive, cap 1 & Max. norm 1 \\
\midrule
Joint condition dropout & 0.30 & 0.10 \\
Per-ratio dropout & 0.20 & --- \\
Logit timestep mean & 1 & 0 \\
\midrule
Generation guidance & 2 & 7.5 \\
Sampling steps & 25 & 25 \\
Fixed validation subset & 64 & 16 \\
Validation interval & 2K steps & 1K steps \\
\bottomrule
\end{tabularx}
\end{table}

\subsection{Conditioning and checkpoint evaluation}
\label{sec:supp_conditioning_diagnostics}

\begin{figure}[t]
\centering
\includegraphics[width=\columnwidth]{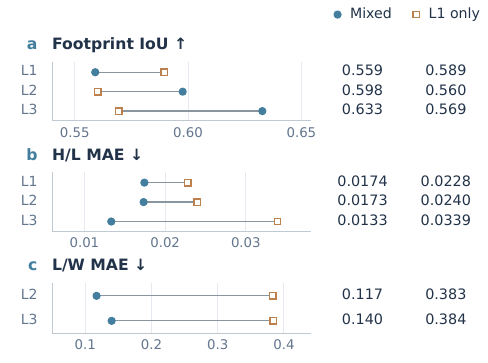}
\caption{\textbf{Sparse-structure generation by input caption.}
Paired 100K EMA checkpoints on 16 buildings per caption level. IoU uses source-grid footprints, and MAE uses requested ratios (Eq.~\ref{eq:supp_ss_metrics}). L1 omits $L/W$.}
\label{fig:supp_caption_comparison}
\end{figure}

\paragraph{Effect of the caption policy.}
On 64 validation buildings with L1 captions, the mixed and L1-only 100K EMA checkpoints give similar velocity MSE ($0.01717$ and $0.01709$). Generation uses 16 buildings from this subset (four per family), paired by caption and seed at guidance 2. L1-only leads in footprint IoU on L1, while mixed leads on L2/L3 and reduces all measured ratio errors (Fig.~\ref{fig:supp_caption_comparison}). On L3, mixed wins 13/16 pairs per metric and retains the IoU lead at guidance 7.5 ($0.627$ vs.\ $0.571$). The policies differ in caption detail and exposure to the numeric plan ratio.

\paragraph{Shape prior without a prompt.}
We draw 64 samples per SS checkpoint with empty captions, shared seeds and guidance 1. We compare their descriptor distributions with the 440 validation shapes, reweighted to the training family mix. The score averages Wasserstein-1 distances for nine descriptors (two global ratios, footprint convexity, rectangularity and compactness, roof roughness, opening count, largest-component fraction and box fill). Each distance is divided by its reference 5th-to-95th percentile range, floored at $0.01$. Lower means closer to the reference distribution. Scores are $0.169$ at initialization, $0.119$ after mixed training and $0.191$ after L1-only training. Both final checkpoints pass connectivity and minimum-extent checks on 63/64 samples.

\paragraph{Numeric input at inference.}
On 64 validation buildings with fixed noise and guidance 2, clearing both ratio flags in mixed 100K EMA while keeping L3 text raises $H/L$ MAE against source grids from $0.019$ to $0.154$ and lowers IoU from $0.579$ to $0.541$. Removing ratio sentences as well gives $0.501$ MAE and $0.481$ IoU. Null conditioning gives $0.352$ MAE and $0.478$ IoU.

For the 13K checkpoint, we separately swap composition text and local measurements, or global ratios in both text and adapter. On 128 L2 examples at fixed noise ($t=0.2,0.5,0.8$), these edits raise velocity MSE by $0.00130$ and $0.00987$, respectively.

\paragraph{Direct and reformatted briefs.}
The 100 direct DRAFT-Bench briefs leave both ratio flags off. The 248-token SS and 77-token SLat limits truncate 11 and 100 briefs, respectively. With the same checkpoints and seeds, Qwen3.8-27B rewrites each brief into a detailed SS caption with estimated ratios and a short SLat caption, both within budget. Raw watertight meshes (every edge shared by two faces) rise from 69/100 to 78/100. Here text alignment uses unscaled Long-CLIP cosine averaged over four raw mesh views against the original brief. It changes from $0.1981$ to $0.1988$ (95\% paired interval $[-0.0012,0.0026]$, bootstrapped by location). Rewriting changes wording, length and numeric inputs together.

\paragraph{Geometry across checkpoints.}
On 424 geographic test buildings (paired L3 prompts, guidance 2, upstream SLat with L1), mixed SS improves $H/L$ MAE from $0.0247$ at 40K to $0.0196$ at 100K. SS footprint IoU changes from $0.6156$ to $0.6152$, and volume IoU against source extrusions changes from $0.4990$ to $0.4886$ (95\% paired bootstrap interval $[-0.0287,0.0079]$). Failed conversions count as zero IoU.

A four-building validation probe fixes SLat input cells, L1 captions and seeds across checkpoints. From upstream to EMA50K, watertight meshes rise from 1/4 to 2/4 on predicted cells and stay at 3/4 on source cells. We average nearest-point distances in both directions between sampled mesh and source surfaces in normalized coordinates. Distances change from $0.0420$ to $0.0418$ on predicted cells and from $0.0090$ to $0.0083$ on source cells.

\subsection{Mesh-to-extrusion cleanup}

Before rescaling from the TRELLIS cube $[-0.5,0.5]^3$, cleanup fills holes of area $A$ if $A<\min(1/1024,0.01A_F)$ or if $A<0.02A_F$ and $2A/P<1/64$. Here $A_F$ is footprint area and $2A/P$ estimates hole width from its perimeter $P$.
\FloatBarrier

\section{Additional Mesh-to-Program Details}
\label{sec:mesh_to_program_suppl}

\paragraph{Parametrization prompt construction.}
The base prompt is a fixed instruction with three substitutions: the target nominal floor area, the site contour and the source massing. The massing is a JSON list of extrusions in site coordinates. Each extrusion stores \texttt{polygons}, the outer ring first and any holes after it, with \texttt{bottom\_elevation} and \texttt{top\_elevation} in metres. Four representations follow, in order. The first is a rendering of the original solid. The second is a JSON copy whose plan is translated to the centroid of the footprint union and rotated so that the long side of the minimum-area bounding rectangle is horizontal; planar coordinates are rounded to millimetres and elevations stay unchanged. Its centroid $(c_x,c_y)$ and angle $\alpha$ recover world coordinates by $x=c_x+\cos\alpha\,u-\sin\alpha\,v$ and $y=c_y+\sin\alpha\,u+\cos\alpha\,v$. The third is the plan of this copy: inward corners with a turning angle below $-1^\circ$ are numbered, and the remaining corners are marked as outward. The fourth lists every vertex of the counterclockwise outer boundary in that frame, with its position, signed turning angle in degrees, positive outward and rounded to $0.01^\circ$, the outgoing-edge direction modulo $180^\circ$, and that edge's length in metres.

\begin{figure*}[p]
  \centering
  \includegraphics[width=\textwidth,height=0.93\textheight,keepaspectratio]{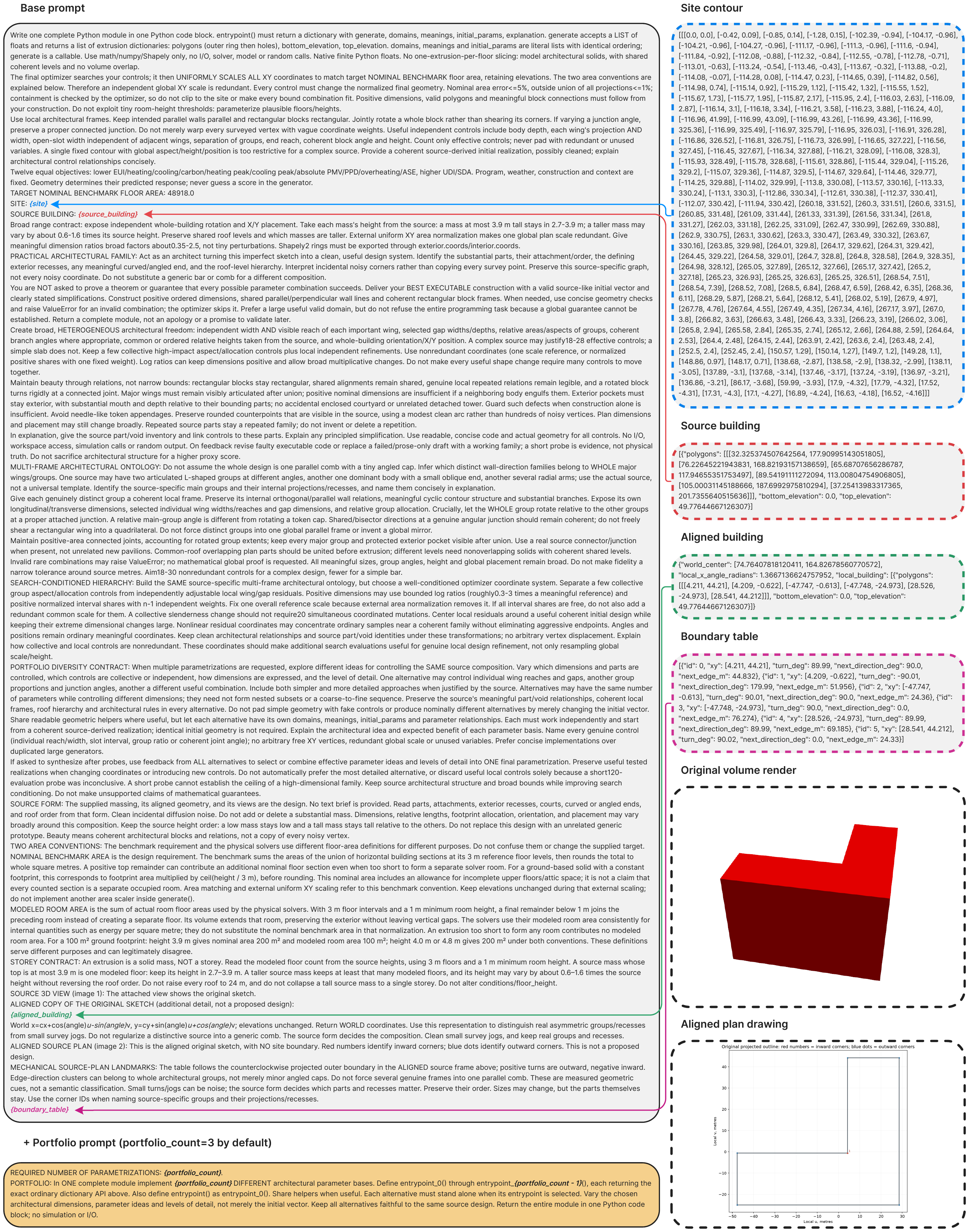}
  \caption{\textbf{Portfolio prompt.}
  The base instruction for one building, filled with the site, target area and source extrusions, then the aligned copy, plan, boundary table and a request for three parameter bases.}
  \label{fig:portfolio_prompt}
\end{figure*}

A portfolio request appends the count $K$ and asks for one module with \texttt{entrypoint\_0} through \texttt{entrypoint\_}$\{K-1\}$, where \texttt{entrypoint} calls \texttt{entrypoint\_0}. Figure~\ref{fig:portfolio_prompt} shows this prompt for one building and $K=3$.

\begin{figure*}[p]
  \centering
  \includegraphics[width=\textwidth,height=0.93\textheight,keepaspectratio]{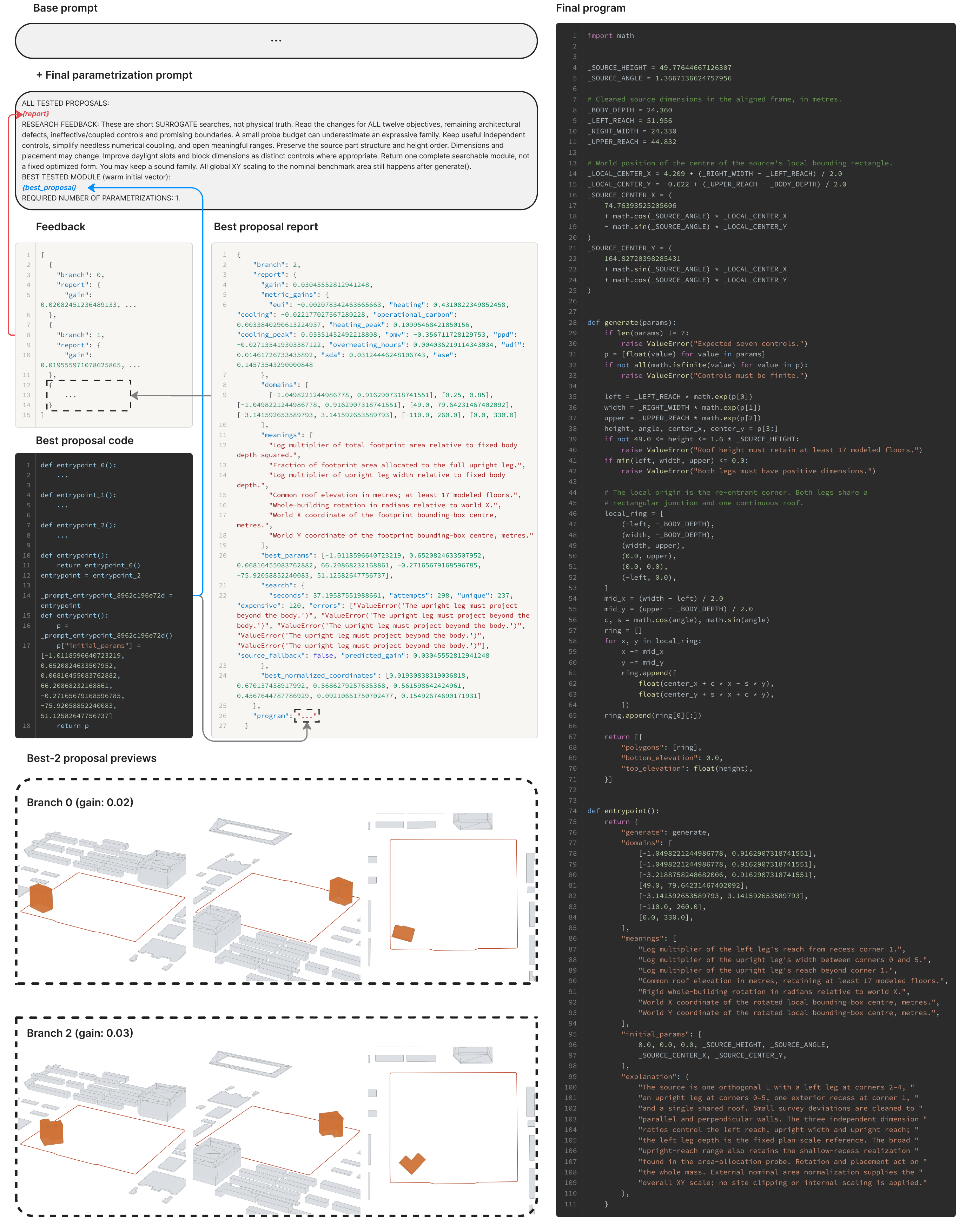}
  \caption{\textbf{Final program prompt.}
  Extends the base prompt of Figure~\ref{fig:portfolio_prompt} with every probe report, the best tested module and the two highest-gain previews. The model returns one program.}
  \label{fig:final_program_prompt}
\end{figure*}

Final program generation reuses that base prompt. It appends a JSON list of every probe. Branch $i$ stores the shared module with \texttt{entrypoint = entrypoint\_}$i$ on the last line, together with the domains, meanings, best vector, aggregate and per-metric surrogate gains, and the search record. A fixed note states that the probes are short surrogate searches. The best tested module is the winning branch; when that probe has a vector, the module keeps the selected entry point and replaces \texttt{initial\_params} with the vector. The original rendering and plan remain attached, together with renderings of the two successful probes of highest surrogate gain, strongest first. The call then asks for one parametrization. Figure~\ref{fig:final_program_prompt} continues Figure~\ref{fig:portfolio_prompt} with this feedback and the program returned for that building.

\paragraph{LLM inference details.}
The portfolio call and the final-program call each run as a separate \texttt{codex exec} process against the authenticated HTTP endpoint \url{https://chatgpt.com/backend-api/codex}. The reported run uses \texttt{gpt-6.1-terra} with reasoning effort \texttt{medium}. The prompt is written to standard input, and each image is passed as a file. The process is ephemeral and sandboxed read-only; application tools and WebSocket transport are disabled. The command sets no temperature, nucleus threshold or random seed. The response must be a JSON object with a single string field, \texttt{text}. The module is the last fenced block in that string, or the entire string when no fence is present.

The portfolio call is issued once, and its text is passed to the probes without an execution check. The final-program call allows two attempts. A transport failure repeats the same request. A module that fails to execute is submitted again with the error and the rejected code. If the second attempt also fails, the building receives no program. On the 100 benchmark buildings the second attempt was invoked once, after the first module failed to execute, and the repeated call returned a valid program.


\section{Additional Optimization Details}
\label{sec:optimization_suppl}

\makeatletter
\DeclareRobustCommand{\param}[1]{%
  \begingroup
  \ttfamily
  \let\param@us\_%
  \def\_{%
    \param@us
    \allowbreak
  }%
  #1%
  \endgroup
}
\makeatother

\paragraph{Performance objectives and technical conditions.}
The method receives the site, the surrounding buildings, an EnergyPlus weather file (EPW), a Radiance weather file (WEA), one program, and one set of constructions. The twelve annual quantities are computed for a candidate massing under this input. Coordinates are metres in a local frame whose $+Y$ axis is north. The site is a list of rings. The first ring is the exterior boundary, and each later ring is a hole. A ring is an open list of $[x,y]$ points; a repeated closing point is dropped, and coordinates are rounded to six decimals. Each surrounding building is a list of extrusions. An extrusion carries a footprint in the same ring format, a bottom elevation, and a top elevation. Honeybee turns these extrusions into detached shades. The ground-facing face is omitted, an extrusion shorter than $0.2\,\mathrm{m}$ is omitted, and a face smaller than $10^{-4}\,\mathrm{m}^{2}$ is omitted. When the input gives no context reflectance, the shades use Honeybee's default shade construction.

EnergyPlus reads the EPW, and Radiance \texttt{gendaymtx} reads the WEA. The columns in Tables~\ref{tab:weather_epw_site}--\ref{tab:weather_wea} are the same files parsed for the surrogate features. The parse requires a full hourly year of 8760 or 8784 rows. It builds the calendar from the row count: 8760 hours are laid on 2017 and 8784 hours on 2016, with hour $0$--$23$, minute $0$, and weekday $0$ for Monday through $6$ for Sunday. Instantaneous EPW columns are rotated by one hour, as in Ladybug, so the last hour moves to the first position. Radiation, illuminance, zenith luminance, and station pressure stay in file order. Integer columns are rounded to the nearest integer before the missing-value test. A value at or above the sentinel in those tables is empty. The parsed record keeps the LOCATION latitude, longitude, time zone, and elevation, together with the hourly columns below. The remaining LOCATION text, the uncertainty flags, and the design-condition, typical-period, ground-temperature, holiday, comment, and data-period records remain in the EPW file. The WEA place name, units flag, and the month, day, and hour of each row remain in the WEA file. Hourly values are read as SI quantities. WEA longitude and time zone follow the Radiance convention, positive to the west. EPW longitude and time zone are positive to the east, and the EPW time zone is in hours. The two WEA irradiance series share their row index with the unrotated EPW columns.

Storey height, window-to-wall ratio, rectangular window split, minimum outdoor-wall area for a window, aperture tolerance, adjacency tolerance, ground depth, door ratio, skylight ratio, and north angle may be supplied with the input. Omitted values are $3\,\mathrm{m}$, $0.4$, on, $0.5\,\mathrm{m}^{2}$, $0.01\,\mathrm{m}$, $0.01\,\mathrm{m}$, $0\,\mathrm{m}$, $0$, $0$, and $0^\circ$. Each extrusion is cut into rooms at the storey height. A leftover shorter than $1\,\mathrm{m}$ is absorbed into the last room, and a room shorter than $1\,\mathrm{m}$ is omitted. Touching rooms are joined within the adjacency tolerance. An outdoor floor whose lowest vertex is above $0.05\,\mathrm{m}$, and an outdoor ceiling whose highest vertex lies more than $0.05\,\mathrm{m}$ below the extrusion top, is adiabatic. Every room receives the same program and the same construction set. Outdoor walls receive windows at the window-to-wall ratio. With the default door and skylight ratios, those windows are the punched openings, while the skylight and interior-window constructions stay assigned to their surface types.

The program is one dictionary, listed in Tables~\ref{tab:program_people}--\ref{tab:program_services}. A fractional schedule is a constant, a list of 24, 8760, or 8784 numbers, a week, a seasonal object, or the name of a Honeybee schedule. A week maps \texttt{weekday}, \texttt{saturday}, and \texttt{sunday} to lists of $[\mathrm{hour},\mathrm{value}]$ that start at hour $0$. An omitted Saturday copies Sunday, and an omitted Sunday copies the weekday. A seasonal object contains \texttt{periods}, and each period has \texttt{start} and \texttt{end} as $[\mathrm{month},\mathrm{day}]$ plus any of those three day profiles. Temperature schedules use the same objects in $^\circ\mathrm{C}$, and humidity schedules use them in percent. Infiltration flow is the reference flow multiplied by its schedule and by $A + B\,|\Delta T| + C\,v_{\mathrm{wind}}$. The four ventilation flows are combined by \param{ventilation\_method}, either \texttt{Sum} or \texttt{Max}. A null \param{ventilation\_flow\_per\_person} removes the ventilation load. \param{gas\_equipment}, \param{service\_hot\_water}, and \param{exhaust} are either null or the dictionaries in Table~\ref{tab:program_services}.

The constructions are the eleven assemblies in Table~\ref{tab:construction}. Layers run from outside to inside. An opaque layer is massive or massless. A massive layer supplies thickness in metres, conductivity in $\mathrm{W}/(\mathrm{m}\cdot\mathrm{K})$, density in $\mathrm{kg}/\mathrm{m}^{3}$, specific heat in $\mathrm{J}/(\mathrm{kg}\cdot\mathrm{K})$, an EnergyPlus roughness name, and thermal, solar, and visible absorptance. Honeybee builds it as an \texttt{EnergyMaterial} from those fields. A massless layer supplies \param{u\_value} in $\mathrm{W}/(\mathrm{m}^{2}\cdot\mathrm{K})$, roughness, and the three absorptances. Honeybee builds it as an \texttt{EnergyMaterialNoMass} with resistance $1/$\param{u\_value}. A window or skylight layer that carries \param{u\_value}, \param{shgc}, and \param{vt}, and that has no conductivity, becomes an EnergyPlus \texttt{WindowMaterial:SimpleGlazingSystem}. Its \param{u\_value} is the glazing $U$ without surface films. A bisection finds the system $u$-factor whose film-corrected layer resistance equals $1/$\param{u\_value}, using the EnergyPlus film coefficients. The same window construction is assigned to the operable opening. A glazing layer with conductivity becomes an \texttt{EnergyWindowMaterialGlazing}, using thickness, conductivity, solar and visible transmittance and reflectance, infrared transmittance, front and back emissivity, and dirt correction. A gas gap is a layer with \param{gas} or \param{gas\_type} in $\{\texttt{Air},\texttt{Argon},\texttt{Krypton},\texttt{Xenon}\}$; its thickness defaults to $0.0127\,\mathrm{m}$.

\begin{table*}[tp]
\centering
\small
\setlength{\tabcolsep}{4pt}
\caption{\textbf{EPW station and calendar.} Location fields and the synthetic hourly timeline.}
\label{tab:weather_epw_site}
\begin{tabularx}{\textwidth}{@{}>{\raggedright\arraybackslash}p{0.30\textwidth} >{\raggedright\arraybackslash}X >{\raggedright\arraybackslash}X@{}}
\toprule
Parameter & Explanation & Value format \\
\midrule
\param{station\_latitude} & Station latitude from the LOCATION record & Float, degrees north \\
\param{station\_longitude} & Station longitude from the LOCATION record & Float, degrees east \\
\param{station\_time\_zone} & Station time zone from the LOCATION record & Float, hours east of UTC \\
\param{station\_elevation} & Station elevation from the LOCATION record & Float, metres \\
\param{climate\_year} & Synthetic year of the hourly timeline & 2017 for 8760 hours; 2016 for 8784 hours \\
\param{climate\_month} & Month of the synthetic timeline & Integer 1--12 \\
\param{climate\_day} & Day of the synthetic timeline & Integer 1--31 \\
\param{climate\_hour} & Hour at the start of each row & Integer 0--23 \\
\param{climate\_minute} & Minute of the synthetic timeline & 0 \\
\param{climate\_weekday} & Weekday of the synthetic timeline & Integer 0 (Monday) through 6 (Sunday) \\
\bottomrule
\end{tabularx}
\end{table*}

\begin{table*}[tp]
\centering
\small
\setlength{\tabcolsep}{4pt}
\caption{\textbf{EPW temperature and radiation.} Thermal state, solar radiation, and daylight illuminance. Instantaneous columns are marked shifted.}
\label{tab:weather_epw_radiation}
\begin{tabularx}{\textwidth}{@{}>{\raggedright\arraybackslash}p{0.34\textwidth} >{\raggedright\arraybackslash}X >{\raggedright\arraybackslash}X@{}}
\toprule
Parameter & Explanation & Value format \\
\midrule
\multicolumn{3}{@{}l}{\textit{Temperature and pressure}} \\
\midrule
\param{dry\_bulb\_temperature} & Dry-bulb temperature & Hourly float, $^\circ\mathrm{C}$; empty if $\ge 99.9$; shifted \\
\param{dew\_point\_temperature} & Dew-point temperature & Hourly float, $^\circ\mathrm{C}$; empty if $\ge 99.9$; shifted \\
\param{relative\_humidity} & Relative humidity & Hourly integer, percent; empty if $\ge 999$; shifted \\
\param{atmospheric\_pressure} & Station atmospheric pressure & Hourly integer, Pa; empty if $\ge 999999$; file order \\
\midrule
\multicolumn{3}{@{}l}{\textit{Radiation}} \\
\midrule
\param{extraterrestrial\_horizontal\_radiation} & Extraterrestrial horizontal radiation & Hourly integer, $\mathrm{Wh}/\mathrm{m}^{2}$; empty if $\ge 9999$; file order \\
\param{extraterrestrial\_direct\_normal\_radiation} & Extraterrestrial direct normal radiation & Hourly integer, $\mathrm{Wh}/\mathrm{m}^{2}$; empty if $\ge 9999$; file order \\
\param{horizontal\_infrared\_radiation} & Horizontal infrared radiation from the sky & Hourly integer, $\mathrm{Wh}/\mathrm{m}^{2}$; empty if $\ge 9999$; shifted \\
\param{global\_horizontal\_radiation} & Global horizontal radiation & Hourly integer, $\mathrm{Wh}/\mathrm{m}^{2}$; empty if $\ge 9999$; file order \\
\param{direct\_normal\_radiation} & Direct normal radiation & Hourly integer, $\mathrm{Wh}/\mathrm{m}^{2}$; empty if $\ge 9999$; file order \\
\param{diffuse\_horizontal\_radiation} & Diffuse horizontal radiation & Hourly integer, $\mathrm{Wh}/\mathrm{m}^{2}$; empty if $\ge 9999$; file order \\
\midrule
\multicolumn{3}{@{}l}{\textit{Illuminance}} \\
\midrule
\param{global\_horizontal\_illuminance} & Global horizontal illuminance & Hourly integer, lux; empty if $\ge 999900$; file order \\
\param{direct\_normal\_illuminance} & Direct normal illuminance & Hourly integer, lux; empty if $\ge 999900$; file order \\
\param{diffuse\_horizontal\_illuminance} & Diffuse horizontal illuminance & Hourly integer, lux; empty if $\ge 999900$; file order \\
\param{zenith\_luminance} & Zenith luminance & Hourly integer, $\mathrm{cd}/\mathrm{m}^{2}$; empty if $\ge 9999$; file order \\
\bottomrule
\end{tabularx}
\end{table*}

\begin{table*}[tp]
\centering
\small
\setlength{\tabcolsep}{4pt}
\caption{\textbf{EPW wind and moisture.} Wind, sky, present weather, and precipitation. All of these columns are shifted.}
\label{tab:weather_epw_wind}
\begin{tabularx}{\textwidth}{@{}>{\raggedright\arraybackslash}p{0.32\textwidth} >{\raggedright\arraybackslash}X >{\raggedright\arraybackslash}X@{}}
\toprule
Parameter & Explanation & Value format \\
\midrule
\multicolumn{3}{@{}l}{\textit{Wind and sky}} \\
\midrule
\param{wind\_direction} & Wind direction & Hourly integer, degrees; empty if $\ge 999$ \\
\param{wind\_speed} & Wind speed & Hourly float, $\mathrm{m}/\mathrm{s}$; empty if $\ge 999$ \\
\param{total\_sky\_cover} & Total sky cover & Hourly integer, tenths; empty if $\ge 99$ \\
\param{opaque\_sky\_cover} & Opaque sky cover & Hourly integer, tenths; empty if $\ge 99$ \\
\param{visibility} & Visibility & Hourly float, km; empty if $\ge 9999$ \\
\param{ceiling\_height} & Ceiling height & Hourly integer, metres; empty if $\ge 99999$ \\
\param{present\_weather\_observation} & Present-weather observation code & Hourly integer; empty if $\ge 9$ \\
\param{present\_weather\_codes} & Present-weather code group & Hourly integer; empty if $\ge 999999999$ \\
\midrule
\multicolumn{3}{@{}l}{\textit{Moisture and precipitation}} \\
\midrule
\param{precipitable\_water} & Precipitable water & Hourly integer, mm; empty if $\ge 999$ \\
\param{aerosol\_optical\_depth} & Aerosol optical depth & Hourly float, thousandths; empty if $\ge 999$ \\
\param{snow\_depth} & Snow depth & Hourly integer, cm; empty if $\ge 999$ \\
\param{days\_since\_last\_snowfall} & Days since the last snowfall & Hourly integer, days; empty if $\ge 99$ \\
\param{albedo} & Surface albedo & Hourly float; empty if $\ge 999$ \\
\param{liquid\_precipitation\_depth} & Liquid precipitation depth & Hourly float, mm; empty if $\ge 999$ \\
\param{liquid\_precipitation\_quantity} & Liquid precipitation duration & Hourly float, hours; empty if $\ge 99$ \\
\bottomrule
\end{tabularx}
\end{table*}

\begin{table*}[tp]
\centering
\small
\setlength{\tabcolsep}{4pt}
\caption{\textbf{WEA fields.} Header values and the two irradiance series, row-aligned with the unrotated EPW columns.}
\label{tab:weather_wea}
\begin{tabularx}{\textwidth}{@{}>{\raggedright\arraybackslash}p{0.34\textwidth} >{\raggedright\arraybackslash}X >{\raggedright\arraybackslash}X@{}}
\toprule
Parameter & Explanation & Value format \\
\midrule
\param{wea\_latitude} & Site latitude from the WEA header & Float, degrees north \\
\param{wea\_longitude} & Site longitude from the WEA header & Float, degrees west \\
\param{wea\_time\_zone} & Standard meridian from the WEA header & Float, degrees west \\
\param{wea\_elevation} & Site elevation from the WEA header & Float, metres \\
\param{wea\_direct\_normal\_radiation} & Direct normal irradiance & Hourly float, $\mathrm{Wh}/\mathrm{m}^{2}$; empty if $\ge 9999$ \\
\param{wea\_diffuse\_horizontal\_radiation} & Diffuse horizontal irradiance & Hourly float, $\mathrm{Wh}/\mathrm{m}^{2}$; empty if $\ge 9999$ \\
\bottomrule
\end{tabularx}
\end{table*}

\begin{table*}[tp]
\centering
\small
\setlength{\tabcolsep}{4pt}
\caption{\textbf{Program: people and lighting.} Occupancy and lighting fields. Schedule objects are defined in the text.}
\label{tab:program_people}
\begin{tabularx}{\textwidth}{@{}>{\raggedright\arraybackslash}p{0.32\textwidth} >{\raggedright\arraybackslash}X >{\raggedright\arraybackslash}X@{}}
\toprule
Parameter & Explanation & Value format \\
\midrule
\multicolumn{3}{@{}l}{\textit{People}} \\
\midrule
\param{people\_per\_area} & Design occupancy density & Float, people/m$^{2}$ of floor \\
\param{occupancy\_schedule} & Fraction of the design occupancy present & Fractional schedule \\
\param{activity\_schedule} & Total metabolic heat per person & W/person, as a schedule or a constant \\
\param{people\_radiant\_fraction} & Radiant share of the sensible body heat & Float in $[0,1]$ \\
\param{people\_latent\_fraction} & Latent share of the total metabolic heat & Float in $[0,1]$, or \texttt{Autocalculate} \\
\param{co2\_generation\_rate} & CO$_2$ generation per watt of activity & Float, m$^{3}$/(s$\cdot$W) \\
\midrule
\multicolumn{3}{@{}l}{\textit{Lighting}} \\
\midrule
\param{lighting\_watts\_per\_area} & Installed lighting power & Float, W/m$^{2}$ of floor \\
\param{lighting\_schedule} & Fraction of the installed lighting power & Fractional schedule \\
\param{lighting\_return\_air\_fraction} & Share of lighting heat taken by return air & Float in $[0,1]$ \\
\param{lighting\_radiant\_fraction} & Radiant share of lighting heat & Float in $[0,1]$ \\
\param{lighting\_visible\_fraction} & Short-wave share of lighting heat & Float in $[0,1]$ \\
\bottomrule
\end{tabularx}
\end{table*}

\begin{table*}[tp]
\centering
\small
\setlength{\tabcolsep}{4pt}
\caption{\textbf{Program: equipment and infiltration.} Electric equipment and infiltration fields.}
\label{tab:program_equipment}
\begin{tabularx}{\textwidth}{@{}>{\raggedright\arraybackslash}p{0.36\textwidth} >{\raggedright\arraybackslash}X >{\raggedright\arraybackslash}X@{}}
\toprule
Parameter & Explanation & Value format \\
\midrule
\multicolumn{3}{@{}l}{\textit{Electric equipment}} \\
\midrule
\param{equipment\_watts\_per\_area} & Installed electric-equipment power & Float, W/m$^{2}$ of floor \\
\param{equipment\_schedule} & Fraction of the installed equipment power & Fractional schedule \\
\param{equipment\_radiant\_fraction} & Radiant share of equipment heat & Float in $[0,1]$ \\
\param{equipment\_latent\_fraction} & Latent share of equipment heat & Float in $[0,1]$ \\
\param{equipment\_lost\_fraction} & Share of equipment heat that leaves the zone & Float in $[0,1]$ \\
\midrule
\multicolumn{3}{@{}l}{\textit{Infiltration}} \\
\midrule
\param{infiltration\_flow\_per\_exterior\_area} & Reference infiltration flow & Float, m$^{3}$/(s$\cdot$m$^{2}$) of exterior surface \\
\param{infiltration\_schedule} & Hourly multiplier of the reference infiltration & Fractional schedule \\
\param{infiltration\_constant\_coefficient} & Constant term of the infiltration correction & Float \\
\param{infiltration\_temperature\_coefficient} & Coefficient of $|T_{\mathrm{in}}-T_{\mathrm{out}}|$ & Float, 1/$^\circ\mathrm{C}$ \\
\param{infiltration\_velocity\_coefficient} & Coefficient of wind speed & Float, s/m \\
\bottomrule
\end{tabularx}
\end{table*}

\begin{table*}[tp]
\centering
\small
\setlength{\tabcolsep}{4pt}
\caption{\textbf{Program: ventilation.} Outdoor-air requirement. A null flow per person removes the load, and the other fields are then omitted.}
\label{tab:program_ventilation}
\begin{tabularx}{\textwidth}{@{}>{\raggedright\arraybackslash}p{0.36\textwidth} >{\raggedright\arraybackslash}X >{\raggedright\arraybackslash}X@{}}
\toprule
Parameter & Explanation & Value format \\
\midrule
\param{ventilation\_flow\_per\_person} & Outdoor air per design person & Float, m$^{3}$/(s$\cdot$person), or null \\
\param{ventilation\_flow\_per\_area} & Outdoor air per floor area & Float, m$^{3}$/(s$\cdot$m$^{2}$) \\
\param{ventilation\_flow\_per\_zone} & Fixed outdoor air per room & Float, m$^{3}$/s \\
\param{ventilation\_ach} & Outdoor-air changes of the room volume & Float, 1/h \\
\param{ventilation\_schedule} & Multiplier of the combined outdoor-air requirement & Fractional schedule \\
\param{ventilation\_method} & Combination of the four outdoor-air terms & \texttt{Sum} or \texttt{Max} \\
\param{ventilation\_effectiveness\_cooling} & Air-distribution effectiveness while cooling & Positive float \\
\param{ventilation\_effectiveness\_heating} & Air-distribution effectiveness while heating & Positive float \\
\param{ventilation\_secondary\_recirculation} & Secondary recirculation fraction used in the ventilation calculation & Float $\ge 0$ \\
\bottomrule
\end{tabularx}
\end{table*}

\begin{table*}[tp]
\centering
\small
\setlength{\tabcolsep}{4pt}
\caption{\textbf{Program: setpoints and service loads.} Thermostat setpoints and the optional service dictionaries.}
\label{tab:program_services}
\begin{tabularx}{\textwidth}{@{}>{\raggedright\arraybackslash}p{0.28\textwidth} >{\raggedright\arraybackslash}X >{\raggedright\arraybackslash}X@{}}
\toprule
Parameter & Explanation & Value format \\
\midrule
\multicolumn{3}{@{}l}{\textit{Setpoints}} \\
\midrule
\param{heating\_setpoint\_schedule} & Air temperature below which the ideal system heats & Temperature schedule, $^\circ\mathrm{C}$ \\
\param{cooling\_setpoint\_schedule} & Air temperature above which the ideal system cools & Temperature schedule, $^\circ\mathrm{C}$ \\
\param{humidifying\_setpoint} & Lower relative-humidity setpoint & Humidity schedule in percent, or null to disable humidification \\
\param{dehumidifying\_setpoint} & Upper relative-humidity setpoint & Humidity schedule in percent, or null to disable dehumidification \\
\midrule
\multicolumn{3}{@{}l}{\textit{Service loads}} \\
\midrule
\param{gas\_equipment} & Gas equipment, or null when the load is absent & Dict with \param{watts\_per\_area} (W/m$^{2}$), \param{schedule} (fraction), \param{radiant\_fraction}, \param{latent\_fraction}, \param{lost\_fraction} \\
\param{service\_hot\_water} & Service hot water, or null when the load is absent & Dict with \param{flow\_per\_area} (L/(h$\cdot$m$^{2}$)), \param{schedule} (fraction), \param{target\_temperature} ($^\circ\mathrm{C}$), \param{sensible\_fraction}, \param{latent\_fraction} \\
\param{exhaust} & Exhaust air, or null when the load is absent & Dict with \param{flow\_per\_area} (m$^{3}$/(s$\cdot$m$^{2}$)), \param{schedule}, \param{fixture\_count}, \param{pressure\_rise} (Pa), \param{efficiency}, \param{balancing\_schedule}. Optional \param{flow\_per\_fixture} (m$^{3}$/s) \\
\bottomrule
\end{tabularx}
\end{table*}

\begin{table*}[tp]
\centering
\small
\setlength{\tabcolsep}{4pt}
\caption{\textbf{Construction assemblies.} The eleven assemblies and the layer schema used for each.}
\label{tab:construction}
\begin{tabularx}{\textwidth}{@{}>{\raggedright\arraybackslash}p{0.24\textwidth} >{\raggedright\arraybackslash}X >{\raggedright\arraybackslash}X@{}}
\toprule
Parameter & Explanation & Value format \\
\midrule
\multicolumn{3}{@{}l}{\textit{Opaque assemblies}} \\
\midrule
\param{exterior\_wall} & Exterior wall & Opaque layers, outside to inside \\
\param{interior\_wall} & Wall between joined rooms & Opaque layers, outside to inside \\
\param{basement\_wall} & Wall in contact with the ground & Opaque layers, outside to inside \\
\param{exterior\_floor} & Floor exposed to outdoor air & Opaque layers, outside to inside \\
\param{ground\_slab} & Floor in contact with the ground & Opaque layers, outside to inside \\
\param{interior\_floor} & Floor of an upper room & Opaque layers, outside to inside \\
\param{roof} & Exterior roof & Opaque layers, outside to inside \\
\param{interior\_ceiling} & Ceiling of a lower room & Opaque layers, outside to inside \\
\midrule
\multicolumn{3}{@{}l}{\textit{Glazing}} \\
\midrule
\param{window} & Exterior glazing, also assigned to the operable opening & One simple-glazing layer: \param{u\_value}, \param{shgc}, \param{vt} \\
\param{skylight} & Skylight glazing & One simple-glazing layer: \param{u\_value}, \param{shgc}, \param{vt} \\
\param{interior\_window} & Interior glazing & One detailed pane: thickness, conductivity, solar and visible transmittance and reflectance, infrared transmittance, \param{emissivity}, \param{emissivity\_back}, \param{dirt\_correction} \\
\bottomrule
\end{tabularx}
\end{table*}

Energy and daylight are evaluated on one Honeybee model. Honeybee cuts the extrusions into rooms, attaches the surrounding shades, joins adjacent surfaces, assigns the program and constructions, and places an ideal-air system in every room. The system is an EnergyPlus \texttt{HVACTemplate:Zone:IdealLoadsAirSystem} with no economizer, no demand-controlled ventilation, no heat recovery, heating supply air at $50^\circ\mathrm{C}$, cooling supply air at $13^\circ\mathrm{C}$, unlimited capacity, and continuous availability. Its fuel-type fields are blank, so EnergyPlus 25.2 applies the IDD defaults, district heating water and district cooling. The ideal-load thermal energy therefore stays off the facility electricity and natural-gas meters.

Honeybee writes the IDF, and EnergyPlus 25.2 runs it with ExpandObjects. The run uses four timesteps per hour, \texttt{FullExterior} solar distribution, a north angle of $0$, an annual period, and hourly output. Sizing is skipped, and the ground temperature is left to EnergyPlus. The hourly results are the zone ideal-load heating and cooling energy, the matching heating and cooling rates, zone air temperature, mean radiant temperature, relative humidity, and operative temperature, together with the meters \texttt{Electricity:Facility} and \texttt{NaturalGas:Facility}. Joules are divided by $3.6\times 10^{6}$ and watts by $10^{3}$. An absent natural-gas series contributes zero. Let $E_{\mathrm{elec}}$ and $E_{\mathrm{gas}}$ be the annual facility electricity and gas, and let $Q_{\mathrm{heat}}$ and $Q_{\mathrm{cool}}$ be the annual ideal-load heating and cooling energy, all in kWh. With a heating COP of $1$ and a cooling COP of $3$,
\[
E_{\mathrm{fuel,elec}} = E_{\mathrm{elec}} + Q_{\mathrm{cool}}/3, \qquad
E_{\mathrm{fuel,gas}} = E_{\mathrm{gas}} + Q_{\mathrm{heat}}/1.
\]
The floor area $A$ is the sum of the Honeybee room floor areas produced by the room cutting above. EUI is $(E_{\mathrm{fuel,elec}}+E_{\mathrm{fuel,gas}})/A$, heating is $Q_{\mathrm{heat}}/A$, and cooling is $Q_{\mathrm{cool}}/A$, in $\mathrm{kWh}/\mathrm{m}^{2}$. Operational carbon divides $0.4\,E_{\mathrm{fuel,elec}} + 0.2\,E_{\mathrm{fuel,gas}}$ by $A$, with the factors in $\mathrm{kg\,CO_{2}}/\mathrm{kWh}$. The heating and cooling peaks are the annual maxima of the hourly sums of the zone ideal-load rates, in kW. Comfort uses the Ladybug timestamps of the EPW. Occupied hours are Monday--Friday, from 08:00 inclusive to 18:00 exclusive. On those hours, \texttt{pythermalcomfort} evaluates ISO 7730:2005 with clothing $0.7\,\mathrm{clo}$, metabolic rate $1.2\,\mathrm{met}$, air speed $0.1\,\mathrm{m}/\mathrm{s}$, external work $0$, and relative humidity clipped to $[1,100]$. Zone values are combined by floor area. PMV is the absolute value of the mean hourly area-weighted vote. PPD is the mean hourly area-weighted predicted percentage. Overheating hours count the occupied hours whose area-weighted operative temperature exceeds $28^\circ\mathrm{C}$. Operative temperature is the reported zone value, and the mean of air temperature and mean radiant temperature when that report is absent.

Daylight uses the same Honeybee model. Honeybee-Radiance writes the scene with the generic visible modifier set: wall reflectance $0.50$, floor $0.20$, ceiling $0.80$, exterior glass transmittance $0.64$, interior glass transmittance $0.88$, and shade reflectances $0.35$ and $0.50$, with zero specularity and roughness. The visible transmittance stored on the glazing construction remains an energy property. The site polygon is triangulated into a Radiance ground plane at $z=-0.2$ with reflectance $0.2$. Sensors lie on a $4\,\mathrm{m}$ grid, $0.8\,\mathrm{m}$ above the largest floor of each room, inset by $0.3\,\mathrm{m}$, and point upward. Radiance 6.0 supplies \texttt{oconv}, \texttt{rcontrib}, and \texttt{gendaymtx}. \texttt{oconv} assembles the materials, the scene, the ground, and a Reinhart glow sky. \texttt{rcontrib} runs twice with \texttt{-I+}, ambient accuracy $0$, $256$ ambient divisions, $10$ processes, \texttt{-dc 1 -dt 0 -dj 0}, and Reinhart sky density $1$ ($146$ patches). The total coefficient matrix uses $2$ ambient bounces. The direct matrix used for ASE uses $1$ bounce, which carries a ray through the glass and leaves out diffuse interreflection. The ambient weight limit is $0.01/256^{b}$ for $b$ bounces. \texttt{gendaymtx -m 1 -O1} expands the WEA, and the direct sky adds \texttt{-d}. Sensor illuminance is
\[
E = 179\,(0.265\,L_{R} + 0.670\,L_{G} + 0.065\,L_{B}),
\]
with $L$ the RGB radiance from the daylight coefficient and the sky matrix. The occupied-hour mask selects the columns. UDI is the fraction of occupied sensor-hours with illuminance in $[100,3000]$ lux. sDA is the fraction of sensors whose occupied hours at or above $300$ lux are at least half of the occupied year. ASE is the fraction of sensors with more than $250$ occupied hours of direct illuminance above $1000$ lux.

\paragraph{Surrogate models training.}
\label{par:surrogate_suppl}
Both the evolution set and the regressor-training set are drawn from the OpenStreetMap massings released with CDBM~\cite{maslov2026cdbm}. Regions used by the benchmark are left out. A site enters the pool when it contains one building and its tagged use maps to a DOE prototype: apartments take priority over offices, and a longer tag wins among the remaining uses. Each candidate is described by CDBM morphology features: floor count and total floor area at a $3\,\mathrm{m}$ storey height; complexity and diversity of side length, turning angle, and extrusion height; and complexity and diversity of circularity, convexity, and elongation. Within each region, a score-based sampler draws a fixed number of buildings across ten bins of these features and across use, with seed $42$. Values outside the accepted ranges are dropped. The evolution set keeps $30$ buildings per region. The regressor-training set repeats the same sampler at $100$ buildings per region after the evolution buildings of that region have been removed.

Surrounding buildings are taken from every site in the region, including sites that were not selected. A neighbor is kept when its footprint meets a disk around the site centroid whose radius is $100\,\mathrm{m}$ plus the longer side of the site bounding box. Its plan is translated into the site frame and rounded to centimetres. Weather is the nearest Climate.OneBuilding TMYx station for 2009--2023. The station archive supplies the EPW and the WEA; when the archive has no WEA, Ladybug writes one from the EPW. The operating program is an area-weighted blend of the DOE 2019 rooms for one prototype. Apartments use the mid-rise prototype at six floors or fewer and the high-rise prototype otherwise. Offices are small below $1{,}600\,\mathrm{m}^{2}$, medium below $15{,}000\,\mathrm{m}^{2}$, and large above that. Hotels are small at $7{,}000\,\mathrm{m}^{2}$ or below and large above that. Every other use cycles through its DOE prototypes in building-identifier order. The climate zone follows the annual cooling degree days above $10^\circ\mathrm{C}$ and heating degree days below $18^\circ\mathrm{C}$, and the construction preset cycles through mass, steel-framed, wood-framed, and metal-building assemblies of the 2019 DOE set for that zone. With probability $0.1$ the preset is stored unchanged. Otherwise a subset of its space types, and a subset of its insulation and structural layers, is scaled by a factor drawn from $[0.70,0.85]$ or $[1.15,1.30]$. An increase is capped so the selected space types still fit in the mix, and the remaining space-type weights are rescaled to preserve their ratios. A larger insulation factor lowers the layer $U$-value; a structural factor also changes the layer thickness. Identical materials share one factor. EnergyPlus and Radiance then label the twelve annual quantities. The evolution labels use $3\,\mathrm{m}$ slices and omit a room shorter than $0.2\,\mathrm{m}$. The regressor-training labels are recomputed with the evaluation room rule: a leftover shorter than $1\,\mathrm{m}$ is absorbed into the last room, and a room shorter than $1\,\mathrm{m}$ is omitted. Each stored row contains the massing, the site, the context, the weather paths, the program, the construction layers, the nominal floor area, the site origin, and the twelve labels.

\begin{figure*}[t]
    \centering
    \includegraphics[width=\textwidth]{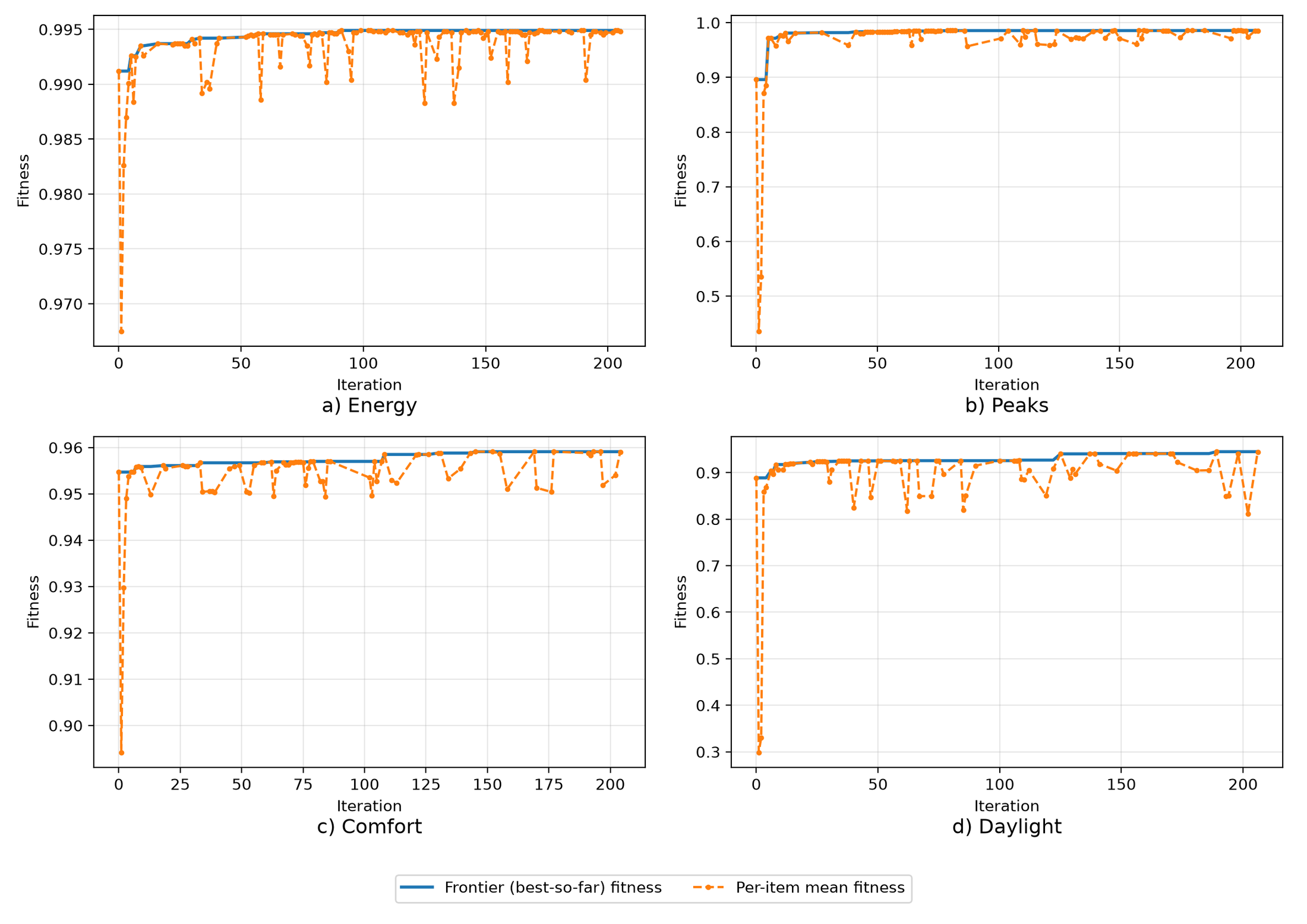}
    \caption{\textbf{Feature-evolution frontiers.}
    Best-so-far fitness and the per-iteration mean of valid programs for the energy, peaks, comfort, and daylight groups.}
    \label{fig:evolution_frontier}
\end{figure*}

Feature programs are evolved separately for energy, peaks, comfort, and daylight with GigaEvo.
Figure~\ref{fig:evolution_frontier} shows the best-so-far fitness and the per-iteration mean of valid programs for each run. Each run uses guided mutation, no lineage memory, and disk storage. The mutator is \texttt{gpt-6.1-terra} at medium reasoning effort, with one request in flight, a $1{,}200\,\mathrm{s}$ request timeout, and JSON-schema output. Each mutation has one parent. The run admits at most $200$ mutants, evaluates one candidate at a time, allows $7{,}200\,\mathrm{s}$ for a stage and $10{,}800\,\mathrm{s}$ for a full candidate, and gives a worker $144\,\mathrm{GiB}$. The archive gate is off, so a mutant is scored before any archive decides whether to keep it.

A candidate is a callable feature program. Its score is computed as follows. The evolution set is loaded once per worker, with a one-hour limit; a warm worker records zero load time. Rows whose twelve labels are all finite are kept, and they are partitioned once into five shuffled folds with seed $42$. The partition is stored with a digest of the data and of the scoring protocol, and a later run refuses the same storage when that digest changes. Each fold also reserves up to $256$ of its test rows for attribution. File paths in the weather input are replaced by the parsed EPW and WEA columns. The program must return one finite numeric row for every input row, with the same feature names and no target names among them, and at least one feature must vary. Every feature carries a declaration of its source columns and of the climate and geometry groups it uses. Extraction is limited to $20\,\mathrm{s}$ per $1{,}000$ rows. Each target is then fit by a separate CatBoost model on each training fold: $500$ iterations, learning rate $0.05$, depth $6$, RMSE loss, eight threads, and seed $42$. The target score is the mean test-fold $R^2$, clipped to $[-1,1]$ and rounded to four decimals. Fitness is the mean of those target scores. TreeSHAP is averaged on the reserved test rows. A failed attribution is recorded and leaves the $R^2$ scores in place. The returned record contains fitness, a validity flag, the per-target scores, the feature, training, attribution, and load times, the feature count, and the archive descriptors below. The companion report sent to the mutator contains the fold scores, the ten strongest features by mean absolute SHAP, their shares and rank variation, and the SHAP mass of each declared climate, geometry, and condition group. An invalid program returns fitness $-1$, zero validity, zero descriptors, and an error string of at most $2{,}000$ characters.

Six MAP-Elites archives receive every valid candidate, with migration disabled. The quality archive has one cell and keeps the highest fitness. The target archive is a binary cell per metric, equal to one when that metric's $R^2$ reaches a fixed threshold: EUI $0.6357$, heating $0.9027$, cooling $0.8705$, operational carbon $0.7159$, heating peak $0.8940$, cooling peak $0.8922$, PMV $0.9462$, PPD $0.9140$, overheating hours $0.4024$, UDI $0.73$, sDA $0.8431$, and ASE $0.8395$. The climate archive has one binary axis for thermal, solar, moisture, and atmospheric exchange, set when a non-constant feature declares that group. The geometry archive does the same for scale, shape, orientation, self-shading, and context obstruction. The condition archive has one binary axis for program and one for construction. The efficiency archive has four cells according to whether extraction used up to $25\%$, $50\%$, $75\%$, or more of its time budget. A parent is drawn by first sampling an occupied archive with weights $0.5$ for quality and $0.1$ for each of the other five, then sampling inside it in proportion to fitness.

The final regressors freeze the valid program of highest fitness in each group, breaking ties by a shorter feature time and then by identifier. Regions are converted to numeric matrices in separate processes, and the raw building dictionaries are released before the next region is read. Optuna then tunes XGBoost, LightGBM, Extra Trees, and CatBoost independently for each of the twelve targets. All four families see the same $1{,}000$ rows, drawn without replacement from the rows whose twelve labels are finite, with seed $42$. Each study maximizes mean five-fold test $R^2$ for $60$ trials of a tree-structured Parzen estimator, on five shuffled folds with seed $42$ and eight threads. XGBoost searches the number of trees from $150$ to $600$, the learning rate log-uniformly from $0.02$ to $0.2$, depth from $2$ to $6$, minimum child weight from $1$ to $20$, row subsampling from $0.7$ to $1$, column subsampling from $0.5$ to $1$, and L2 regularization log-uniformly from $0.1$ to $20$. LightGBM uses the same tree count and learning-rate ranges, $7$ to $63$ leaves, $8$ to $40$ minimum samples in a leaf, feature and bagging fractions from $0.5$ and $0.7$ up to $1$, and the same L2 range, with bagging at every iteration. Extra Trees fixes $500$ trees and searches depth from $4$ to $20$, minimum leaf size from $1$ to $20$, and the feature fraction from $0.3$ to $1$. CatBoost searches $200$ to $1{,}500$ iterations, depth from $4$ to $8$, the same learning-rate range, L2 leaf regularization log-uniformly from $1$ to $10$, minimum data in a leaf from $1$ to $30$, and bagging temperature from $0$ to $1$. The highest mean $R^2$ wins. An equal score selects the later family in the order above. That family is refit on every row whose label for that target is finite. A further five-fold $R^2$ of the saved hyperparameters on those rows is recorded separately; the fitted model and the $1{,}000$-row score are left unchanged.

\paragraph{Building performance optimization.}

\begin{figure}[H]
    \centering
    \includegraphics[width=\columnwidth]{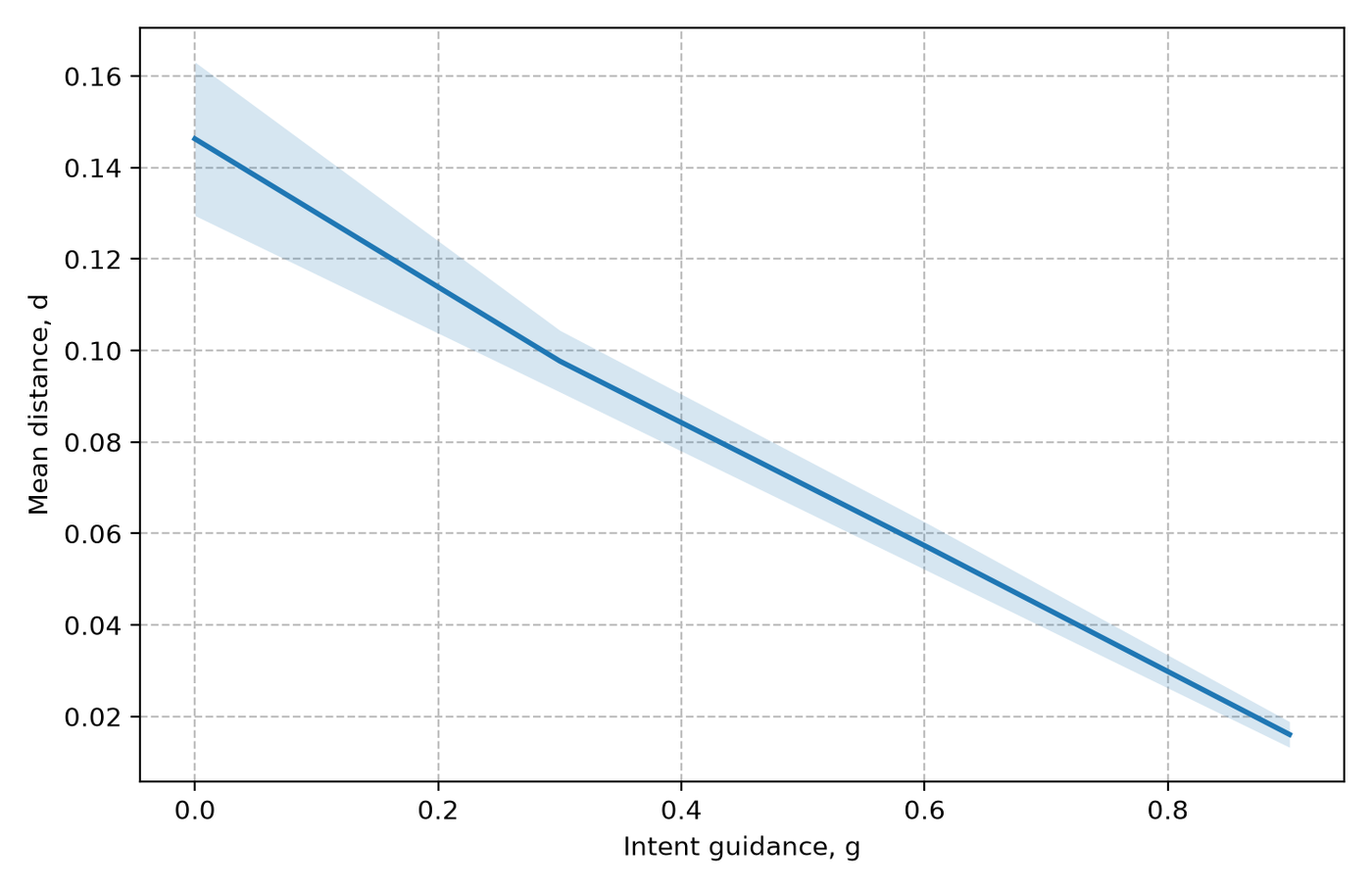}
    \caption{\textbf{Distance under intent guidance.}
    Mean distance of the optimized massing from the source form on the benchmark.
    The band is a $95\%$ confidence interval of the mean.}
    \label{fig:chamfer}
\end{figure}

After the plan scale, a candidate $B$ is tested against the target floor area $A_{\star}$ and the site $S$.
Its nominal area $A_{\mathrm{nom}}(B)$ is the sum, rounded to the nearest square metre, of the areas of the union of extrusion footprints on the horizontal sections at elevations $0,3,6,\ldots\,\mathrm{m}$.
A section includes an extrusion when it lies at or above that extrusion's bottom and strictly below its top.
The area and site errors are
\begin{equation}
e_A(B)=\left|\frac{A_{\mathrm{nom}}(B)}{A_{\star}}-1\right|,
\qquad
e_S(B)=\frac{|\Pi(B)\setminus S|}{|\Pi(B)|},
\end{equation}
where $\Pi(B)$ is the union of the horizontal projections of all extrusions, including overhangs and holes in the site and in the footprints.
The search keeps a candidate when $e_A(B)\le 0.05$ and $e_S(B)\le 10^{-4}$.

Intent guidance compares such a candidate with the source massing $B_0$.
Each extrusion contributes the vertices of its rings, omitting a repeated closing vertex, at its bottom and top elevations.
Horizontal coordinates are centered on that massing and divided by the diagonal $D$ of the minimum-area rectangle of the source plan; elevations are measured from the lowest source vertex and divided by the source height $H$.
Let $P$ and $Q$ be these normalized point sets for $B$ and $B_0$, and let $T$ be a rigid motion that rotates and translates only in the horizontal plane. The distance is
\begin{equation}
\begin{aligned}
d(B,B_0)&=\min_{T}\frac{d_{\rightarrow}(T)+d_{\leftarrow}(T)}{2},\\
d_{\rightarrow}(T)&=\frac{1}{|P|}\sum_{p\in P}\min_{q\in Q}\|T(p)-q\|,\\
d_{\leftarrow}(T)&=\frac{1}{|Q|}\sum_{q\in Q}\min_{p\in P}\|T(p)-q\|.
\end{aligned}
\end{equation}
The minimum is taken over the alignments reached from the four right-angle orientations of the two footprint rectangles.
For guidance $g\in(0,1]$ the candidate is rejected when
\begin{equation}
d(B,B_0)>0.2(1-g).
\end{equation}

Figure~\ref{fig:chamfer} plots this distance for the massing returned on the benchmark at $1{,}500$ feasible evaluations.
The mean falls as $g$ increases from $0$ to $0.9$; the band is a $95\%$ confidence interval of that mean.

\FloatBarrier

\section{Evaluation Details}
\label{sec:evaluation_suppl}

\paragraph{Benchmark collection.}

Site circularity is $4\pi A/P^{2}$, with $A$ and $P$ the area and perimeter of the site polygon, and a neighbour counts when the site polygon lies within $100\,\mathrm{m}$ of its footprint.
The ranking regressors shortlist the $1{,}000$ sites from these predictions with seed $42$.
A prediction enters the ranking when it is finite and lies in $[0,\infty)$ for the energy, peak, and PMV quantities, in $[5,100]$ for PPD, in $[0,2620]$ for overheating hours, and in $[0,1]$ for UDI, sDA, and ASE.
Difficulty is the percentile of that prediction, with a low UDI or sDA and a high value of any other metric ranked as difficult.
Each program and each climate zone is first represented by its most difficult site whose twelve predictions all lie in these ranges.
The remaining places cycle through the metrics: the sites are ordered from most to least difficult on that metric, and one site is drawn from a prefix of the list.
The prefix is the shorter of the hardest $10\%$ and the shortest head that still contains every program and climate zone left in the list.

\begin{figure*}[t]
    \centering
    \includegraphics[width=\textwidth]{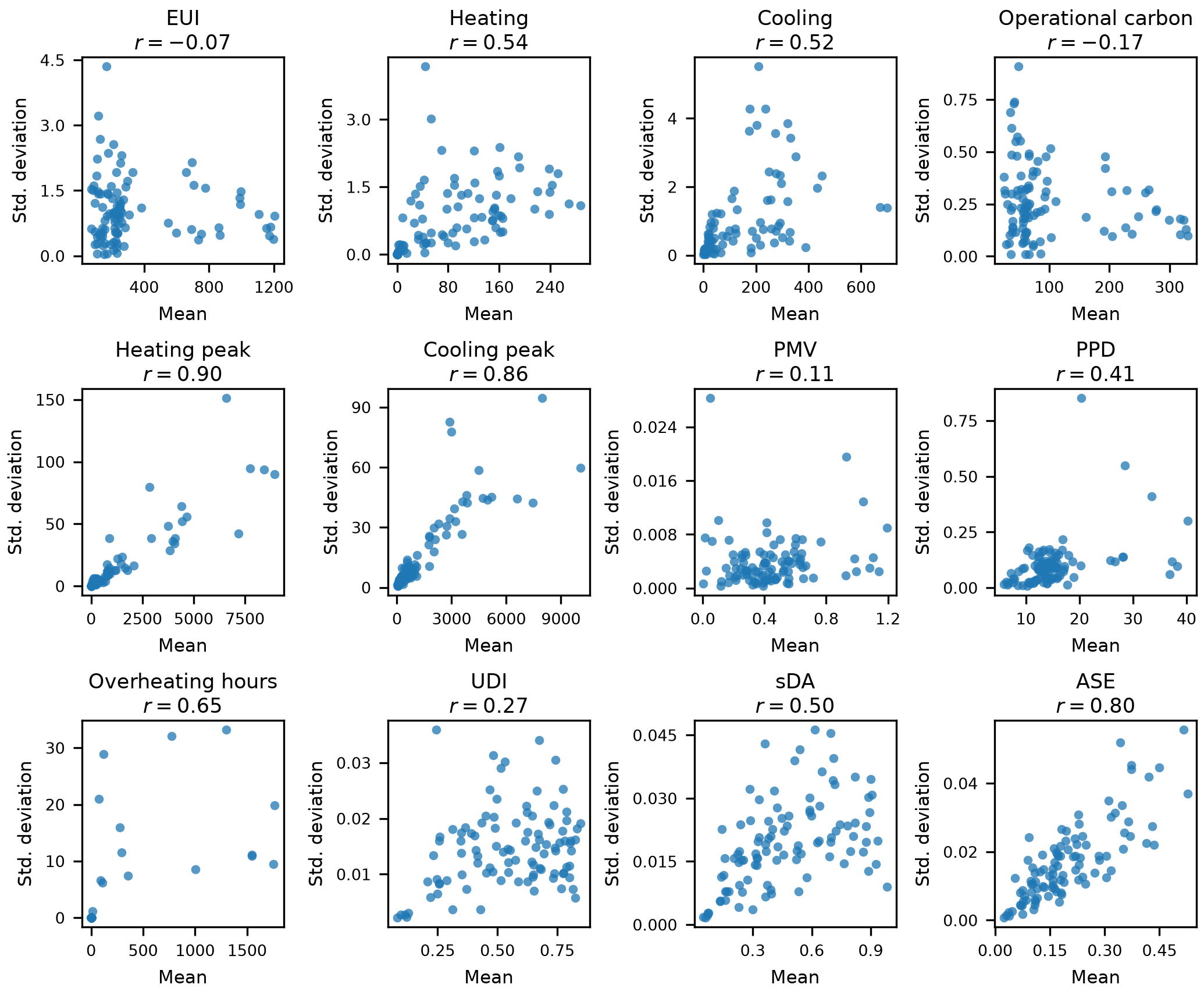}
    \caption{\textbf{Difficulty and perturbation spread.}
    Each point is one of the 100 tasks: the mean of a metric against its standard deviation across the ten shapes, with $r$ their Pearson correlation.}
    \label{fig:benchmark_spread}
\end{figure*}

Each retained massing is then perturbed up to $5{,}000$ times with seed $42$.
A trial moves two to five distinct vertices, each by at most half the shorter side of the minimum-area rectangle of the footprint and in a random direction.
A shape is kept when every footprint is valid and covered by the site, the extrusion volumes do not overlap, and its floor area is within $2\%$ of the source.
That floor area sums, over extrusions, the footprint area times the number of storeys whose height is at least $0.2\,\mathrm{m}$.
A site that does not yield ten distinct shapes is dropped.
For the final $100$ tasks, the mean and standard deviation are taken over the ten simulated values of each metric.
Sites whose standard deviation falls below the median for that metric are removed, and the rest are ordered from the most difficult mean to the least.
Sampling again cycles through the metrics with seed $42$, drawing from the shorter of the hardest $20\%$ and the shortest head that covers the programs and climate zones still available, and a program is closed once it accounts for ten tasks. Figure~\ref{fig:benchmark_spread} shows these two quantities for the $100$ tasks.
The coefficient $r$ above each panel is the Pearson correlation between the mean and the standard deviation.
The briefs were written in Russian, translated into English by Codex, and checked by the authors of the descriptions.

The stored neighbourhood, the ten-bin draw, and the assignment of weather, operating program, and construction follow the dataset pipeline for the method surrogates in \hyperref[par:surrogate_suppl]{Surrogate models training}.
On this candidate pool each region contributes $100$ buildings, and the bins use only the complexity and diversity features.

\paragraph{Evaluation metrics.}

Each submitted mesh is rendered in Mitsuba from eight views.
The camera sits at elevation $12.5^\circ$ from the center of the mesh bounding box, at azimuths $22.5^\circ+45^\circ v$ for $v=0,\ldots,7$, and looks at the point above the plan center and $38\%$ of the way up the mesh.
Its distance is $1.08\,R/\sin(19^\circ)$, where $R$ is half the bounding-box diagonal and $19^\circ$ is half of the $38^\circ$ vertical field of view, so the mesh fills the frame with a small margin.
The sun is a disk of half-angle $0.55^\circ$ at elevation $27^\circ$ and $65^\circ$ to the left of the camera; the sky rotates with it, and every view therefore has the same relative light.
The mesh is a rough warm plaster, the ground is a diffuse grey slab large enough to fill the frame, and the image is a $768\times768$ path-traced frame with $256$ samples per pixel and at most six bounces.
On CUDA the OptiX denoiser is mixed with the raw frame at weights $0.6$ and $0.4$.
The result is exposed by $0.68$, passed through the filmic curve $(x(2.51x+0.03))/(x(2.43x+0.59)+0.14)$, and stored as $8$-bit sRGB.

CLIP uses the image and text encoders of Jina-CLIP-v1~\cite{koukounas2024jinaclip}.
A brief is truncated at $8{,}192$ tokens.
With $E_I$ and $E_T$ the two encoders and a bar denoting unit length,
\begin{equation}
\mathrm{CLIP}
= \frac{100}{8N}\sum_{i=1}^{N}\sum_{v=1}^{8}
\left\langle \overline{E_I(I_{i,v})},\,\overline{E_T(t_i)} \right\rangle,
\end{equation}
where $I_{i,v}$ is view $v$ of task $i$, $t_i$ is its full brief, and $N$ counts tasks whose mesh is present.

Fr\'echet distance compares the same views with the reference set below~\cite{heusel2017fid}.
Inception features are the $2{,}048$-dimensional pool of the FID Inception network after a bilinear resize to $299\times299$ and a map of pixel values from $[0,1]$ to $[-1,1]$.
DINOv2 features are the $768$-dimensional class token of ViT-B/14 after a resize to a shortest side of $256$, a center crop to $224\times224$, and ImageNet normalization~\cite{oquab2024dinov2}.
For either feature, let $\mu$ and $\Sigma$ be the mean and the sample covariance of the reference views, and $\mu'$ and $\Sigma'$ the same quantities for the submitted views. Then
\begin{equation}
\mathrm{FD}^{2}
= \|\mu-\mu'\|^{2}
+ \mathrm{Tr}\!\left(\Sigma+\Sigma'-2(\Sigma\Sigma')^{1/2}\right).
\end{equation}
The trace of the square root is the sum of the square roots of the eigenvalues of $\Sigma\Sigma'$.
When that product is not numerically a covariance, both matrices receive $10^{-6}$ on the diagonal and the product is recomputed.

Kernel distance is the unbiased squared maximum mean discrepancy with the same features~\cite{binkowski2018kid}.
With feature dimension $d$ and kernel $k(x,y)=(x^{\top} y/d+1)^{3}$,
\begin{equation}
\begin{aligned}
\mathrm{KD}
&= \frac{1}{n(n-1)}\sum_{i\neq j} k(x_i,x_j)
+ \frac{1}{m(m-1)}\sum_{i\neq j} k(y_i,y_j) \\
&\quad - \frac{2}{nm}\sum_{i,j} k(x_i,y_j),
\end{aligned}
\end{equation}
where $x$ are the reference features and $y$ the submitted ones.
The value is left unscaled.
A task without a mesh is omitted from CLIP, FD, and KD.

The reference images come from the OSM buildings in the benchmark regions.
Each building is scored by the quality classifier of Section~\ref{sec:diffusion}, and a building is kept when the probability of the accepted class is at least $0.9$.
The surviving buildings are drawn by the ten-bin sampler of \hyperref[par:surrogate_suppl]{Surrogate models training}, once over the whole pool rather than within each region, with seed $42$ and no use axis, and the draw keeps $10{,}000$ buildings.
Each massing is moved so that the center of its footprint bounding box lies at the origin.
Its extrusions receive a recess $0.5\,\mathrm{m}$ tall and $0.5\,\mathrm{m}$ deep at every $3\,\mathrm{m}$ storey line that falls strictly inside the volume.
The eight views of these meshes are the $80{,}000$ reference images.

\paragraph{Text2BIM.}
Adapted Text2BIM~\cite{du2024text2bim} keeps its agent roles and code repair. The method receives the massing of the building that stood on the benchmark site in the CDBM dataset~\cite{maslov2026cdbm} as its editable starting point, together with two views of the massing, the brief and the technical conditions of the task. The Programmer's Python tools for extrusion editing replace its original building-modelling software (Vectorworks). The scripts set each volume's polygonal profile and its bottom and top elevations. New massings require non-overlapping volumes on a $3\,\mathrm{m}$ storey grid, with the lowest base at ground level. The floor-area check and the daylight surrogate features use this storey height. Excluding overlaps prevents double counting when summing extrusion volumes for the energy surrogates. The initial massing and feasible candidate massings are scored with the surrogates of Section~\ref{sec:surrogates}. A new candidate receives these predictions if its total floor area is within $5\%$ of the target in the technical conditions and at most $0.01\%$ of the combined horizontal projection of its volumes lies outside the site. If it misses either tolerance, it receives a geometry-only report and remains eligible for selection. Every role uses GPT-6.1 Terra at medium reasoning effort. Each task has a 900-second search budget starting after input preparation and covering planning, model calls, code execution, repairs and candidate evaluation. In place of Solibri's issue list, the Reviewer receives the current scene, archived candidates and their available reports. We ask it to check composition, storey counts and major voids against the brief before comparing performance predictions. It selects an evaluated candidate and guides the Programmer's next edit to the current scene. At termination we keep the last completed reviewer selection. The CDBM example massing is returned unchanged when no review has completed.

\paragraph{EvoMass.}
We run EvoMass~0.4.3, with its additive massing generator and single-objective SSIEA evolver, in Rhino~8. Its simulation-based fitness is replaced by the twelve surrogates. EvoMass receives no brief and no initial massing, so the objective is $G_i=-J$, the negation of the objective in Section~\ref{sec:surrogates}, computed against a reference prism in place of $B_0$. The prism is the site outline scaled about its centroid and extruded to the target area. Candidates beyond the 5\% area and 1\% site tolerances are penalized in proportion to their violation. 

The generator uses seven additive units and a fill factor of 0.25. Massings grow on a $7.2\,\mathrm{m}$ column grid with $3\,\mathrm{m}$ storeys and 4--14 bays per side; bays are widened beyond $7.2\,\mathrm{m}$ on 38 tasks to respect the upper limit, and narrowed on two tasks because EvoMass fails on three-bay grids. EvoMass's own target-area option made candidates roughly $10\times$ slower and is disabled. Instead, the grid covers a rectangular region of the site sized so that a typical design meets the target area: in preliminary runs, designs filled about 30\% of the grid volume, so the region area times the maximum storey count is at most $A_{\rm target}/0.3$. The rectangle is placed where it overlaps the site most and retains a median of 68\% of the site area (12--95\%). This region is a choice of our adaptation and limits where the baseline may build. 

SSIEA uses three islands of ten individuals, tournament size 8, and selection rate 0.5, with optimal Latin-hypercube initialization and $k$-means clustering disabled. The generation limit is 1{,}000, corresponding to 12{,}030 evaluations, so the time budget always terminates the search. Each task has 900 seconds of wall-clock time, including Rhino start-up; candidates arriving after the limit are discarded, and the feasible candidate with the best objective among all evaluated candidates is returned. Tasks ran on one laptop (Intel Core i5-10210U, 12\,GB RAM), where candidate generation is single-threaded and takes about 3 seconds, of which surrogate scoring takes about 0.3. EvoMass evaluates a median of 284 candidates per task (133--521), 15\% of them feasible, and all 100 outputs are feasible, with a median area error of 2.9\% and at most 0.03\% of the footprint outside the site for 2 outputs. Under the surrogates, the returned massing improves on the reference prism for 50 of 100 tasks.

\onecolumn
\subsection{End-to-end examples}
\begin{figure}[H]
    \centering
    \includegraphics[width=\textwidth]{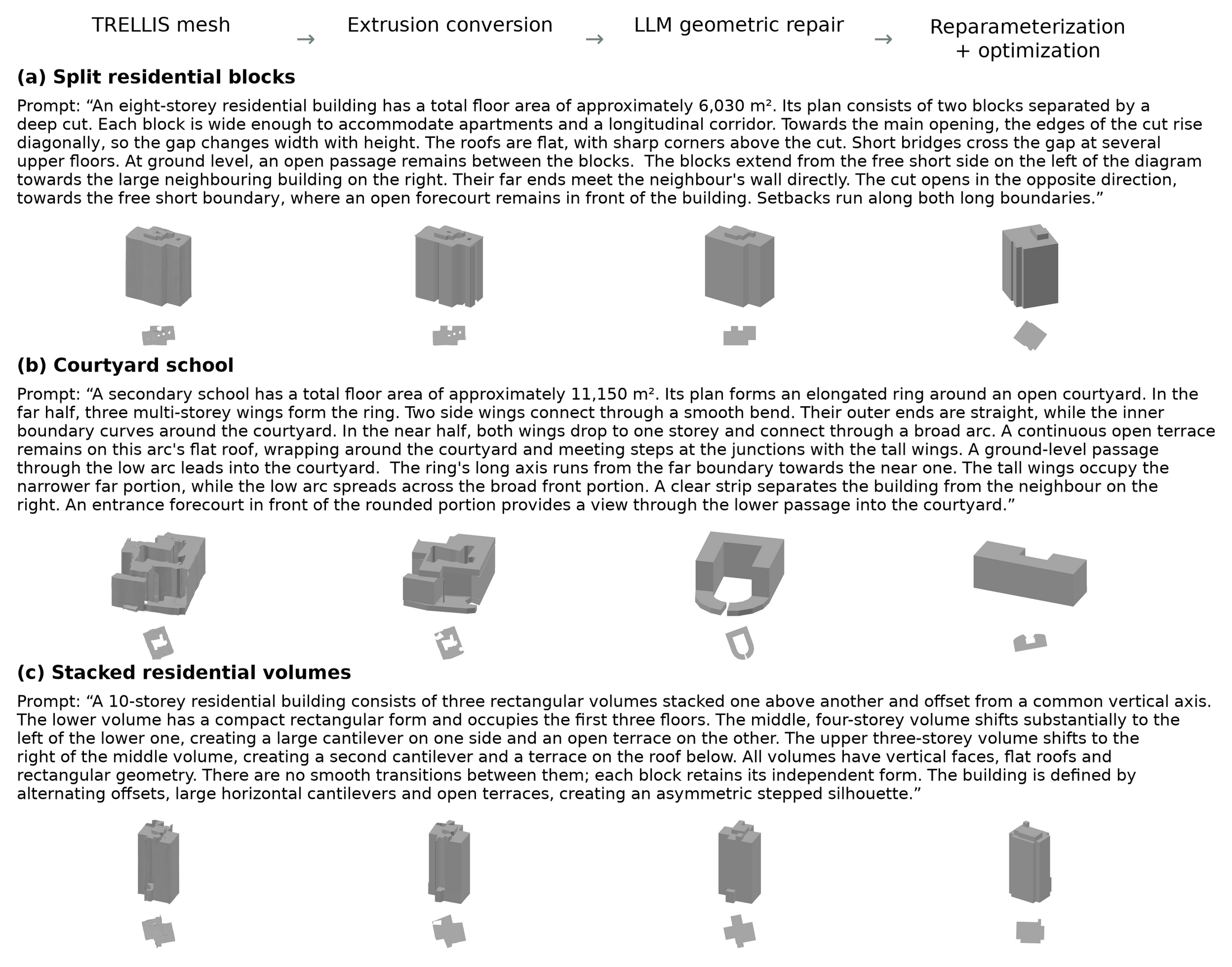}
    \caption{\textbf{From TRELLIS generation to optimized massing.}
    The oblique and roof views use shared cameras and materials, with each stage centered and uniformly scaled. The figure shows the full briefs, which are truncated as needed during inference. In the school example (b), the broad courtyard visible after repair gives way to a shallow notch in the final plan.}
    \label{fig:supp_diffusion_examples}
\end{figure}

Figure~\ref{fig:supp_diffusion_examples} follows three DRAFT-Bench briefs from the TRELLIS mesh through extrusion conversion and LLM repair to the massing selected by surrogate-guided optimization.

\end{document}